\PassOptionsToPackage{table}{xcolor}
\documentclass[sn-mathphys-num]{d2cm-jnl}

\usepackage{xcolor}
\usepackage{pifont}
\usepackage{amsmath,amssymb,amsfonts}
\usepackage{multirow}
\usepackage{float}
\usepackage{placeins}
\usepackage{booktabs}
\usepackage{hyperref}
\usepackage{tabularx}
\usepackage{array}
\usepackage{booktabs}
\usepackage[table]{xcolor}

\definecolor{myblue}{HTML}{3B6EA5}

\usepackage{xspace}

\newcommand{\ModelName}{D2CM\xspace}

\begin{document}

\title[]{Discrete-to-Continuous Latent Mapping for Autoregressive Text Rendering}

\author[1]{\fnm{Songjie} \sur{Wu}}\email{songjiewu@csu.edu.cn}\equalcont{These authors contributed equally to this work.}
\author[1]{\fnm{Jingru} \sur{Tan}}\email{tanjingru@csu.edu.cn}
\equalcont{These authors contributed equally to this work.}
\author[1]{\fnm{Dongxing} \sur{Mao}}\email{m962479949@gmail.com}
\author*[1]{\fnm{Alex Jinpeng} \sur{Wang}}\email{jinpengwang@csu.edu.cn}

\affil*[1]{\orgname{Central South University}}

\abstract{
Autoregressive (AR) models have emerged as a unified framework for vision-language understanding and generation, demonstrating strong semantic planning and instruction-following capabilities.
However, AR models remain less reliable than diffusion models in text rendering.
Discrete visual tokenizers discard local details during vector quantization (VQ), while prior work mainly addresses this issue by designing stronger tokenizers, which typically requires retraining or adapting the AR backbone when the tokenizer interface changes.
We take a fundamentally different route: mapping internal VQ-domain features into a continuous VAE latent space for more faithful reconstruction.
Specifically, we propose Discrete-to-Continuous Latent Mapping (\ModelName{}), a plug-and-play latent mapping framework that alleviates the tokenizer-side reconstruction bottleneck without modifying the pretrained AR model or tokenizer.
\ModelName{} injects complementary VQ-domain features into a frozen diffusion backbone through a ControlNet-style residual pathway, leveraging its latent generative prior without finetuning the backbone.
Since only the post-hoc mapping branch is trained, \ModelName{} substantially reduces the training cost compared with AR retraining or training a new tokenizer.
Experiments across Janus Pro, TAR-7B, and Lumina-mGPT with LlamaGenVQ and ChameleonVQ show that \ModelName{} consistently improves OCR-oriented text fidelity while preserving reconstruction quality.
For example, \ModelName{} improves OCR accuracy from 56.62\% to 80.10\% on StyledTextVisionBlend with fine-tuned Janus Pro at 512 resolution, and from 35.72\% to 50.06\% on StyledTextSynth with fine-tuned Lumina-mGPT at 1024 resolution.
}


\maketitle

\section{Introduction}
\label{sec:intro}

Autoregressive (AR) models have emerged as a unified framework for vision-language understanding and generation~\cite{chameleon2024,wu2024janus,chen2025januspro}.
By treating images as sequences of discrete visual tokens, AR models naturally integrate with the language modeling~\cite{ramesh2021zeroshot,yu2022scaling,esser2021taming,lee2022autoregressive,ding2021cogview}.
This formulation enables strong semantic planning, complex scene composition, and unified multimodal generation systems~\cite{yu2022scaling,sun2024llamagen,chameleon2024,liu2024luminamgpt,chen2025januspro,han2025tar}.
Yet despite these strengths, AR models significantly lag behind diffusion models in one critical area: text rendering~\cite{nichol2022glide,saharia2022photorealistic,rombach2022high}.
Even state-of-the-art AR models frequently produce images with broken strokes, blurred boundaries, or incorrect character structures in text regions~\cite{chen2023textdiffuser,tuo2024anytext,yang2023glyphcontrol,zeng2024textctrl,tai2025textcrafter,wang2025textatlas5m}.

It is well understood that discrete visual tokenizers introduce a fundamental bottleneck: vector quantization maps continuous visual signals onto a finite codebook, which inevitably discards fine-grained details~\cite{esser2021taming,yu2022vectorquantized,yu2022scaling,lee2022autoregressive}.
These discarded details, including character strokes, sharp boundaries, and subtle contrast patterns, are precisely what text rendering demands~\cite{esser2021taming,yu2022vectorquantized,yu2024language,lin2025vtbench}.
As a result, semantically plausible token sequences may produce degraded text structures after VQ decoding.
Text rendering therefore provides a sensitive test case for the reconstruction bottleneck of VQ tokenizers.

A natural fix is to build a stronger tokenizer. 
Prior work has improved tokenizer fidelity through better codebook learning, codebook usage, and residual or hierarchical quantization~\cite{yu2022vectorquantized,lee2022autoregressive,cao2023efficientvqgan}. 
Recent methods further explore compact token sequences, scalar or soft quantization, and more expressive tokenizer architectures~\cite{mentzer2024finite,yu2024language,yu2024image,kim2025democratizing,chen2025softvqvae,he2025flowtok}.
These methods raise the reconstruction ceiling of VQ-based generation. 
However, modifying the tokenizer often changes the token space and decoder interface used by existing AR models~\cite{esser2021taming,yu2022scaling,lee2022autoregressive,sun2024llamagen,yu2024language}. 
Thus, existing AR models typically require large-scale retraining or substantial adaptation.
Another possible route is to use pretrained diffusion models for restoration or image editing~\cite{ho2020denoising,meng2022sdedit,rombach2022high,li2025diffusionrestoration}.
However, when the condition is the final VQ-decoded image, it can inherit quantization artifacts and decoder-side reconstruction bias from the tokenizer~\cite{esser2021taming,yu2022vectorquantized,lee2022autoregressive,lin2025vtbench}, making faithful recovery difficult.

\begin{figure}[htbp]
    \centering
    \includegraphics[width=\linewidth]{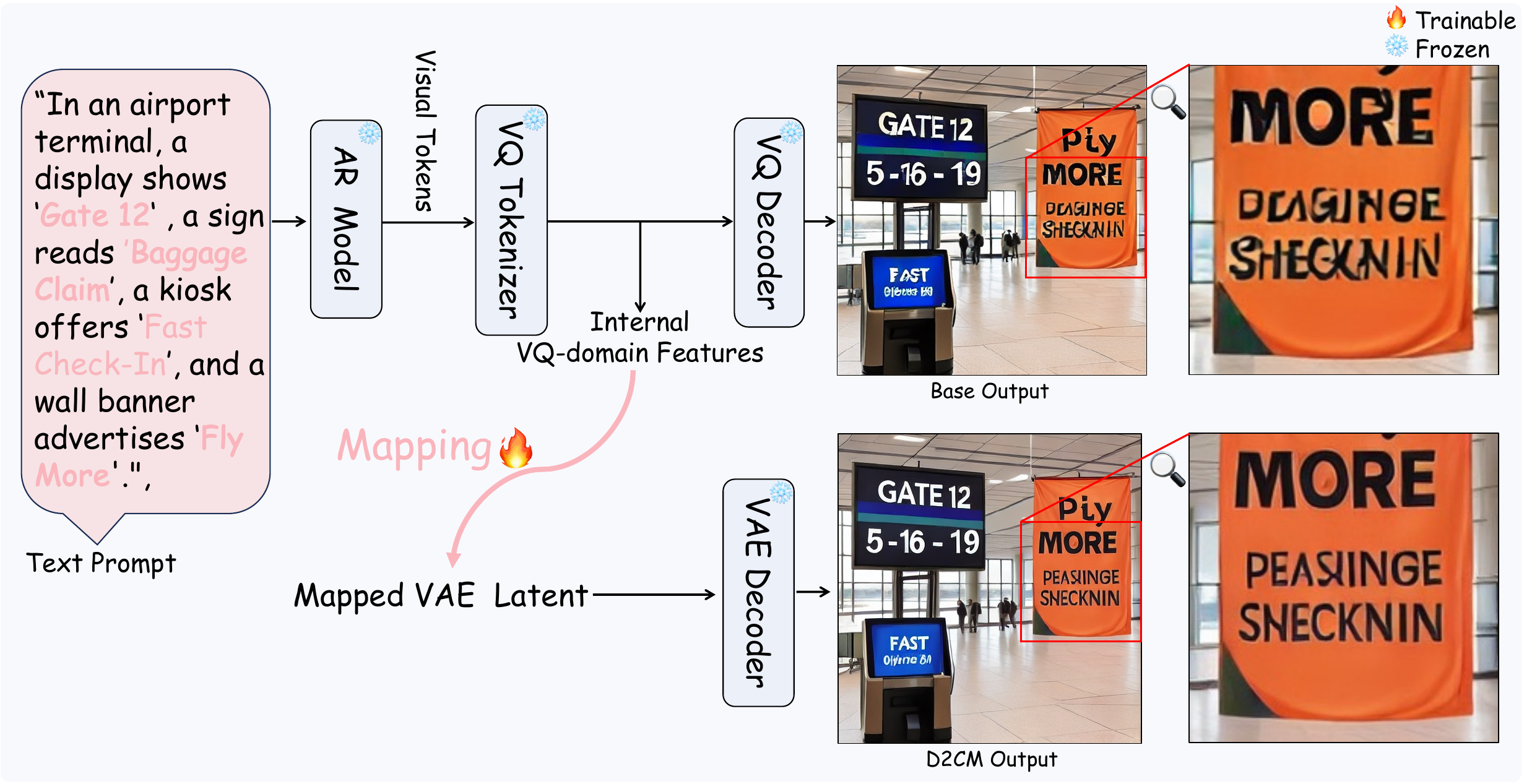}
\caption{
\textbf{Motivation and low-cost training design of \ModelName{}.}
\ModelName{} preserves the original AR and VQ pipeline, and trains only a post-hoc mapping branch from internal VQ-domain features to the continuous VAE latent space.
This improves text reconstruction without costly AR retraining or tokenizer replacement.
Flame and snowflake icons denote trainable and frozen components, respectively.
}
    \label{fig:d2cm_motivation}
\end{figure}

We take a different route.
Rather than replacing the tokenizer or restoring the decoded image, we ask: \textbf{can we use the internal features of the existing VQ pathway to recover details weakened by quantization?}
To answer this question, we propose Discrete-to-Continuous Latent Mapping (\ModelName{}), a plug-and-play framework for VQ-based AR image generation.
As illustrated in Fig.~\ref{fig:d2cm_motivation}, conventional VQ-based AR reconstruction directly decodes predicted visual tokens with the original VQ decoder, leaving the output constrained by tokenizer-side reconstruction.
In contrast, \ModelName{} preserves the AR model, VQ tokenizer, and token space, and trains only a lightweight post-hoc branch from internal VQ-domain features.
These features are mapped into a continuous VAE latent space, providing a more faithful reconstruction path without tokenizer replacement, AR retraining, or direct restoration of the degraded VQ-decoded image.

The mapping is non-trivial.
Directly learning a feature-to-latent transformation would require modeling a high-dimensional and structured VAE latent space from limited VQ-domain cues.
To alleviate this learning difficulty, \ModelName{} leverages the strong generative prior of a frozen pretrained latent diffusion backbone.
Only a lightweight VQ-conditioned residual branch is trained to guide latent-space denoising.
To compensate for information lost during quantization, \ModelName{} combines codebook-level quantized representations with decoder-level features from the original VQ pathway.
These internal signals provide complementary semantic and spatial guidance, enabling efficient discrete-to-continuous latent mapping while keeping the AR model, tokenizer, and token space unchanged.

\ModelName{} ties the reconstruction improvement to the original generation path while avoiding AR retraining, tokenizer replacement, and direct reliance on degraded pixel-level outputs. 
Experiments show that \ModelName{} improves OCR-oriented text fidelity in most tested settings across AR backbones, VQ tokenizers, benchmarks, and resolutions, while generally preserving reconstruction quality.
The improvements are most pronounced when the upstream AR model provides meaningful text-aware token predictions, showing that \ModelName{} can better exploit informative token structures for faithful reconstruction.
For example, \ModelName{} improves the accuracy of text-specific Janus Pro~\cite{chen2025januspro} on StyledTextVisionBlend~\cite{wang2025textatlas5m} from 56.62\% to 80.10\% at 512 resolution.
It also improves the accuracy of text-specific Lumina-mGPT~\cite{liu2024luminamgpt} on StyledTextSynth~\cite{wang2025textatlas5m} from 35.72\% to 50.06\% at 1024 resolution.

This work makes three contributions. 
\emph{i.} We formulate the text rendering limitation of VQ-based AR generation as a discrete-to-continuous latent mapping problem, distinct from tokenizer redesign and pixel-level diffusion restoration. 
\emph{ii.} We propose \ModelName{}, a multi-level VQ-conditioned mapping framework that combines codebook-level quantized representations and decoder-level features from the VQ pathway, and maps them into the continuous VAE latent space through a ControlNet-style residual pathway.
\emph{iii.} We demonstrate consistent improvements in both AR generation and direct reconstruction across multiple backbones, tokenizers, resolutions, and benchmarks, while requiring only low-cost post-hoc branch training without retraining the AR backbone or replacing the tokenizer.

\section{Related Work}
\label{sec:related}

\subsection{Autoregressive Image Generation}
\label{subsec:ar_generation}

Visual autoregressive (AR) models generate images by modeling visual tokens as discrete sequences~\cite{ramesh2021zeroshot,esser2021taming,yu2022scaling,lee2022autoregressive,tian2024visual}.
This formulation connects image generation with the sequence modeling paradigm of Large Language Models (LLMs), and has been extended to high-resolution synthesis, multimodal modeling, and content-rich text-to-image generation~\cite{yu2022scaling,sun2024llamagen,chameleon2024,liu2024luminamgpt,chen2025januspro,han2025tar}.
Many existing systems improve AR generation through stronger token prediction objectives and larger model capacity~\cite{yu2022scaling,sun2024llamagen,chen2025januspro}.
Others improve the visual token interface itself through better visual tokenization~\cite{yu2022vectorquantized,yu2024language,yu2024image}.
Recent work also improves visual AR generation by regularizing the consistency between the AR generator and the tokenizer interface~\cite{he2025rear}.
Together, these advances improve global semantic planning, complex scene composition, and multimodal generation ability.
These works mainly strengthen the generative prior over token sequences, leaving the reconstruction quality of a fixed tokenizer less explicitly addressed.

This tokenizer-side reconstruction stage is nevertheless critical to the final image quality.
Even when the predicted token sequence is semantically plausible, limited tokenizer reconstruction can still degrade local structures such as character strokes, boundaries, and fine contrast patterns~\cite{yu2022vectorquantized,yu2024language,lin2025vtbench,wang2025beyond}.
This limitation is especially visible in text-rich scenes, where small reconstruction errors can break strokes, blur character boundaries, or reduce readability~\cite{chen2023textdiffuser,tuo2024anytext,wang2025textatlas5m,mao2026rda}.
In contrast to works that improve AR generation mainly through token prediction or model scaling, our work targets the reconstruction stage after token prediction.

\subsection{Tokenizer Bottlenecks in Discrete Visual Generation}
\label{subsec:tokenizer_bottleneck}

Visual tokenizers define the discrete image representation used by VQ-based AR models~\cite{esser2021taming,yu2022vectorquantized,lee2022autoregressive}.
Their design determines both the token interface learned by the AR backbone and the visual information preserved during tokenization.
Prior work has improved tokenizer fidelity through better codebook learning, residual or hierarchical quantization, and more expressive tokenizer architectures~\cite{razavi2019generating,yu2022vectorquantized,lee2022autoregressive,cao2023efficientvqgan,zheng2022movq}.
Recent studies further explore compact token sequences, scalar or soft quantization, semantic regularization, and text-aware tokenizer designs~\cite{mentzer2024finite,yu2024language,yu2024image,kim2025democratizing,chen2025softvqvae,he2025flowtok,qu2025tokenflow,zhang2023regularized}.
These methods reduce quantization and reconstruction errors and raise the reconstruction ceiling of VQ-based generation, showing that tokenizer design is critical to generation quality.

However, this tokenizer-centered route is not always easy to apply to trained AR systems.
Since the tokenizer defines the discrete token space, replacing or substantially modifying it may change the code distribution, vocabulary semantics, and decoder interface~\cite{yu2022scaling,sun2024llamagen,yu2024language}.
The AR backbone may then require retraining or substantial adaptation to remain compatible with the new tokenizer.
Recent systems such as MAGVIT-v2~\cite{yu2024language}, TiTok~\cite{yu2024image}, UniTok~\cite{ma2025unitok}, and TA-Tok~\cite{kim2025democratizing} highlight the importance of tokenizer design, but they still mainly improve or replace the tokenizer itself.
In contrast, our goal is to improve the reconstruction path associated with an existing tokenizer, while preserving the original token space and AR interface.

\subsection{Bridging Discrete Tokens and Continuous Latents}
\label{subsec:continuous_alignment}

Discrete visual tokens provide an effective interface for AR generation, but hard quantization can discard continuous visual variations that are important for local fidelity~\cite{esser2021taming,yu2022vectorquantized,lin2025vtbench}.
Continuous VAE latents preserve richer local information and support high-fidelity reconstruction, but bridging them with discrete next-token prediction remains non-trivial~\cite{rombach2022high,yang2026vaevq,wang2025tokenbridge}.
Recent work has explored this discrete-continuous gap from the tokenizer side.
VQ-Diffusion models a conditional diffusion process over VQ-based latent representations~\cite{gu2022vqdiffusion}.
VAEVQ aligns VQ tokenization with a continuous VAE latent prior~\cite{yang2026vaevq}, TokenBridge quantizes pretrained continuous VAE features for AR modeling~\cite{wang2025tokenbridge}, and SoftVQ-VAE relaxes nearest-neighbor quantization with soft categorical posteriors~\cite{chen2025softvqvae}.
Together, these methods indicate the importance of incorporating continuous latent structure into visual tokenization.

These tokenizer-side methods help bridge discrete and continuous representations, but they mainly rely on redesigning, adapting, or retraining the tokenizer.
As a result, they are less directly applicable to trained VQ-based AR pipelines, where the token space has been fixed.
Another possible route is to keep the tokenizer unchanged and use pretrained diffusion models for image editing or restoration~\cite{meng2022sdedit,rombach2022high,hertz2022prompt,mokady2023nulltext,saharia2022palette,lugmayr2022repaint,brooks2023instructpix2pix,li2025diffusionrestoration}.
However, in our setting, using the final VQ-decoded image as the diffusion condition can be problematic, as it may contain quantization artifacts and decoder-side reconstruction bias introduced by the tokenizer~\cite{yu2022vectorquantized,lin2025vtbench}.
In contrast, \ModelName{} builds its condition from internal VQ-domain features produced by the original tokenizer, rather than relying on external text-aware controls such as glyphs, masks, or layout guidance~\cite{chen2023textdiffuser,tuo2024anytext,yang2023glyphcontrol,zeng2024textctrl}.
This enables post-hoc discrete-to-continuous latent mapping for existing VQ-based AR pipelines while keeping the VQ tokenizer and the AR backbone fixed.

\section{Method}
\label{sec:method}

\subsection{Preliminaries}
\label{subsec:preliminaries}

We first define the VQ-domain features, AR token generation process, and continuous VAE latent space used throughout the method.

\paragraph{VQ-domain Features.}
Following VQ-based visual tokenizers~\cite{esser2021taming,yu2022vectorquantized,lee2022autoregressive}, given an input image $x$, the tokenizer encodes it into latent features:
\begin{equation}
z = \mathcal{E}_{vq}(x),
\end{equation}
where $\mathcal{E}_{vq}$ denotes the tokenizer encoder. 
For each spatial location $(i,j)$, the quantizer assigns $z^{(i,j)}$ to its nearest entry in a codebook $\mathcal{C}=\{e_k\}_{k=1}^{K}$:
\begin{equation}
k^{(i,j)} = \arg\min_{k \in \{1,\ldots,K\}} 
\left\| z^{(i,j)} - e_k \right\|_2,
\qquad
z_q^{(i,j)} = e_{k^{(i,j)}} .
\end{equation}
The indices $\{k^{(i,j)}\}$ are flattened into a discrete token sequence $s_{1:L}$ for AR modeling. 

During reconstruction, the VQ decoder progressively transforms the codebook-level quantized latent $z_q$ through a sequence of decoder blocks before producing the final image. 
Let $h_0=z_q$ denote the decoder input. 
For the $M$ decoder blocks before the final output layer, we write
\begin{equation}
h_m = \mathcal{D}_{vq}^{(m)}(h_{m-1}), \quad m=1,\ldots,M,
\end{equation}
where $\mathcal{D}_{vq}^{(m)}$ denotes the $m$-th decoder block and $h_m$ is the corresponding decoder feature. 
We take the last intermediate feature map before the output layer as the decoder-level feature:
\begin{equation}
F_{\mathrm{dec}} = h_M .
\end{equation}
The final output layer then maps $F_{dec}$ to the reconstructed image:
\begin{equation}
\hat{x}_{vq} = \mathcal{D}_{vq}^{\mathrm{out}}(F_{dec}).
\end{equation}
We refer to $z_q$ and $F_{dec}$ as internal VQ-domain features, where $z_q$ provides codebook-level information and $F_{dec}$ provides decoder-level spatial information.

\paragraph{Autoregressive Token Generation.}
Following autoregressive visual token generation~\cite{ramesh2021zeroshot,yu2022scaling,lee2022autoregressive}, the AR model factorizes the discrete token distribution as
\begin{equation}
p_\theta(s_{1:L}) = \prod_{i=1}^{L} p_\theta(s_i \mid s_{<i}),
\end{equation}
where $\theta$ denotes the AR model parameters. 
At inference time, the sampled token sequence is reconstructed through the original VQ tokenizer.

\paragraph{Latent Diffusion and Continuous VAE Space.}
Latent diffusion models perform denoising in the latent space of a pretrained autoencoder rather than directly in pixel space~\cite{rombach2022high}. 
Given an image $x$, the VAE encoder maps it into a continuous latent representation, which we denote by $z_c$ for simplicity:
\begin{equation}
z_c = \mathcal{E}_{vae}(x).
\end{equation}
The VAE decoder reconstructs the image from this latent:
\begin{equation}
\hat{x} = \mathcal{D}_{vae}(z_c).
\end{equation}
Here, $\mathcal{E}_{vae}$ and $\mathcal{D}_{vae}$ denote the VAE encoder and decoder, respectively. 
A diffusion model is trained in this latent space by adding noise to the latent representation at timesteps and learning a denoising U-Net to predict the added noise~\cite{ho2020denoising,rombach2022high}. 
Compared with discrete VQ latents, the continuous VAE latent space preserves richer local variations and provides a suitable target space for high-fidelity reconstruction~\cite{esser2021taming,yu2022vectorquantized,rombach2022high}. In this work, we use the frozen Stable Diffusion VAE latent space as the continuous target space for discrete-to-continuous latent mapping. 
The exact construction of the target latent $z_c$ and the forward diffusion process are defined in Sec.~\ref{subsec:objective}.

\subsection{\ModelName{} Framework}
\label{subsec:d2cm_framework}

\subsubsection{Motivation}
\label{subsec:d2cm_motivation}

Although AR models predict discrete token sequences, the final image is still reconstructed through the VQ tokenizer~\cite{esser2021taming,yu2022scaling,lee2022autoregressive}. 
Thus, local fidelity is constrained not only by token prediction, but also by quantization loss and decoder-side reconstruction capacity. 
Compared with discrete VQ codes, continuous VAE latents avoid codebook discretization and provide a smoother target space for high-fidelity reconstruction~\cite{rombach2022high}. 
Rather than replacing the tokenizer, this observation motivates us to improve reconstruction by mapping VQ-domain representations to a continuous VAE latent space.

This mapping is inherently challenging from both the condition and target sides.
On the condition side, vector quantization maps continuous visual variations to a finite codebook, so different local patterns, such as stroke widths, boundary positions, or contrast details, may share similar or even identical quantized representations~\cite{esser2021taming,yu2022vectorquantized,lee2022autoregressive}.
As a result, the quantized latent alone cannot uniquely determine a high-fidelity VAE latent.
This motivates the use of complementary internal tokenizer features beyond the codebook-level latent.
On the target side, the continuous VAE latent space is high-dimensional and structured, making it difficult to learn a stable discrete-to-continuous mapping without an explicit generative prior~\cite{rombach2022high}.
\ModelName{} therefore leverages the continuous latent prior of a pretrained latent diffusion backbone, rather than learning the full mapping from scratch~\cite{ho2020denoising,rombach2022high}.
With the diffusion backbone frozen, \ModelName{} only learns to translate internal VQ-domain features into effective denoising guidance, rather than learning the entire discrete-to-continuous mapping from scratch.

\begin{figure}[tbp]
    \centering
    \includegraphics[width=\linewidth]{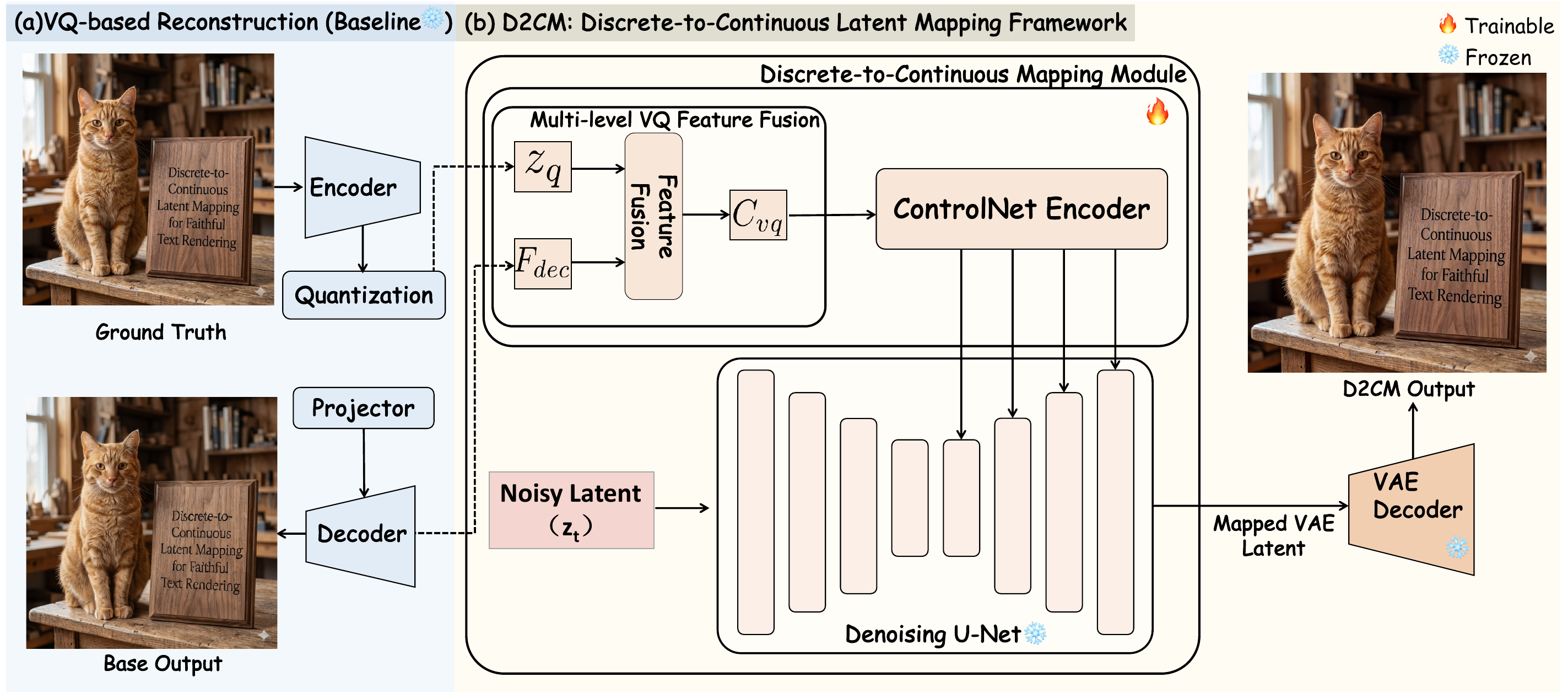}
    \caption{
    \textbf{Overview of \ModelName{}.}
    Compared with standard VQ-based reconstruction, \ModelName{} preserves the original AR and VQ pipeline while adding a VQ-to-VAE latent mapping branch guided by internal VQ-domain features.
    Flame and snowflake icons denote trainable and frozen components, respectively.
    }
    \label{fig:framework}
\end{figure}

\subsubsection{Framework Overview}
\label{subsec:framework_overview}

Fig.~\ref{fig:framework} presents the overall pipeline of \ModelName{}.
As shown in Fig.~\ref{fig:framework}(a), the standard VQ-based reconstruction path encodes an input image into latent features, quantizes them into discrete codebook entries, and reconstructs the image with the original VQ decoder.
This path provides the discrete token interface required by VQ-based AR generation, but its reconstruction fidelity is constrained by quantization loss and the reconstruction capacity of the VQ tokenizer.

\ModelName{} keeps the original VQ pathway unchanged and adds a discrete-to-continuous latent mapping branch, as shown in Fig.~\ref{fig:framework}(b).
The branch extracts internal VQ-domain features from the original decoding path and converts them into a VQ-domain condition $C_{vq}$.
Conditioned on $C_{vq}$, the mapping branch performs denoising in the continuous VAE latent space and produces a mapped VAE latent $\hat{z}_c$, which is decoded by the frozen VAE decoder.
By using a frozen pretrained latent diffusion backbone, \ModelName{} reuses the continuous latent prior of Stable Diffusion while confining task-specific learning to a ControlNet-style residual pathway~\cite{zhang2023adding}.
This alleviates the difficulty of learning the mapping, as the trainable components only need to adapt internal VQ-domain features into effective denoising guidance.

This design separates token prediction, latent mapping, and image decoding. 
The AR model and VQ tokenizer preserve the original discrete generation interface, the trainable mapping branch constructs $C_{vq}$ and performs VQ-conditioned latent mapping, and the frozen VAE decoder performs the final reconstruction. 
The trainable and frozen components are indicated in Fig.~\ref{fig:framework}.

\subsubsection{Multi-level VQ Feature Fusion}
\label{subsec:multilevel_vq_fusion}

Given the codebook-level quantized latent $z_q$ and decoder-level feature $F_{dec}$, \ModelName{} constructs a VQ-domain condition $C_{vq}$ through a multi-level feature fusion module.
The quantized latent $z_q$ preserves codebook-level token identity, but loses fine continuous variations during vector quantization.
To complement it, we use $F_{dec}$, a decoder-level intermediate feature that carries denser spatial structure and decoder-side reconstruction cues from the original VQ decoding path.

Specifically, $z_q$ and $F_{dec}$ are first projected to a shared channel dimension and aligned to a common conditioning resolution.
The aligned features are then concatenated and passed through a lightweight multi-level VQ feature fusion module, producing the VQ-domain condition $C_{vq}$ for the subsequent denoising process.
At the end of the fusion module, we use a zero-initialized convolution so that the conditioning signal starts from a near-zero residual and is introduced progressively during training.

\begin{figure}[tbp]
    \centering
    \includegraphics[width=\linewidth]{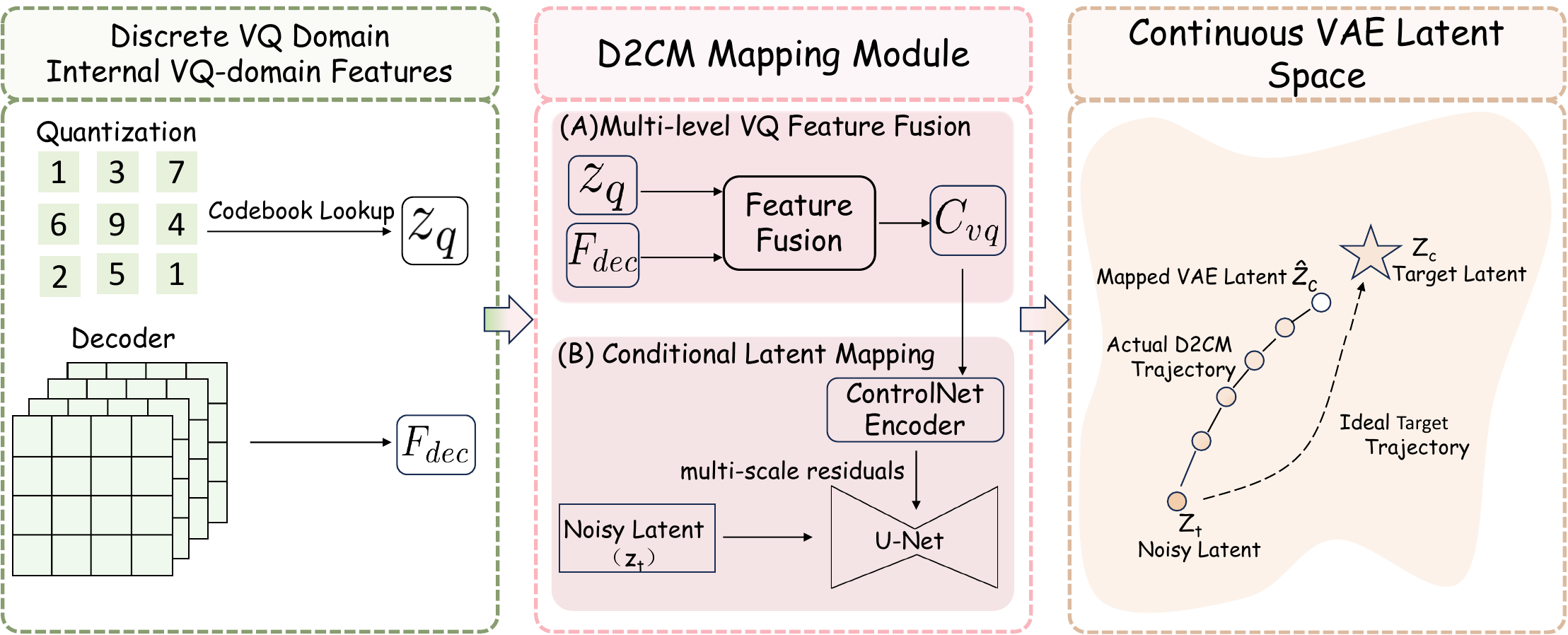}
    \caption{
    \textbf{Mechanism of discrete-to-continuous latent mapping.}
    The codebook-level quantized latent $z_q$ and decoder-level feature $F_{dec}$ are fused into a multi-level VQ-domain condition $C_{vq}$.
Conditioned on $C_{vq}$, the frozen denoising U-Net maps the noisy latent $z_t$ to a mapped VAE latent $\hat{z}_c$ in the continuous VAE latent space.
    }
    \label{fig:alignment_mechanism}
\end{figure}

\subsection{Mechanism of Discrete-to-Continuous Latent Mapping}
\label{subsec:alignment_mechanism}

Fig.~\ref{fig:alignment_mechanism} illustrates how \ModelName{} realizes discrete-to-continuous latent mapping from the discrete VQ domain to the continuous VAE latent space.
As shown in the left and middle panels, the original VQ pathway provides the codebook-level quantized latent $z_q$ and decoder-level feature $F_{dec}$, which are fused into the VQ-domain condition $C_{vq}$.
This condition provides structured guidance for the subsequent mapping process by combining codebook-level token identity from $z_q$ with decoder-side spatial structure from $F_{dec}$.

Given $C_{vq}$ and a latent state $z_t$ at timestep $t$, the ControlNet-style encoder converts the condition into multi-scale residual controls for the frozen denoising U-Net.
During training, $z_t$ is obtained by forward diffusion from the target VAE latent $z_c$, whose construction is defined in Sec.~\ref{subsec:objective}.
Conditioned on the VQ-domain guidance, the frozen U-Net performs denoising in the continuous VAE latent space and produces a mapped VAE latent $\hat{z}_c$.

Ideally, the denoising process would recover the target VAE latent $z_c$ encoded from the original image.
However, the VQ-domain condition does not contain all continuous local details, since some fine-grained variations are lost during vector quantization.
Therefore, the learned mapping does not exactly invert the discrete tokens back to the original latent.
Instead, it uses the semantic and spatial cues provided by the VQ pathway to produce a mapped VAE latent $\hat{z}_c$ that approaches the target latent $z_c$.

\subsection{Training Objective}
\label{subsec:objective}

\ModelName{} is trained using paired VQ-domain conditions and continuous VAE targets extracted from the same ground-truth image.
Given an image $x$, the frozen VQ pathway provides the codebook-level quantized latent $z_q$ and the decoder-level feature $F_{dec}$, which are fused into the VQ-domain condition $C_{vq}$.
The same image is also encoded by the frozen Stable Diffusion VAE to obtain the continuous target latent $z_c$ following the standard latent scaling convention~\cite{rombach2022high}.
This paired construction allows \ModelName{} to learn a mapping from internal VQ-domain features to continuous VAE latents, without requiring AR-generated samples during training.

Training follows the standard conditional denoising objective used in latent diffusion and ControlNet~\cite{ho2020denoising,rombach2022high,zhang2023adding}.
For reconstruction training, the frozen text encoder receives an empty prompt, and the text embedding is omitted from the notation for clarity.
At each training step, Gaussian noise is added to the target latent $z_c$ at timestep $t$ to obtain a noisy latent $z_t$.
The trainable ControlNet-style encoder converts $C_{vq}$ into residual controls, which guide the frozen denoising U-Net to predict the added noise:
\begin{equation}
\mathcal{L}_{\mathrm{diff}}
=
\mathbb{E}_{x,t,\epsilon}
\left[
\left\|
\epsilon -
\epsilon_{\theta}\!\left(z_t, t; C_{\mathrm{vq}}\right)
\right\|_2^2
\right],
\end{equation}
where $\epsilon_{\theta}$ denotes the frozen denoising U-Net, and the dependence on $C_{vq}$ is implemented through the trainable residual branch.

Only the VQ feature fusion module and the ControlNet-style encoder are optimized.
The VQ tokenizer, Stable Diffusion VAE, and denoising U-Net remain frozen.
In this way, \ModelName{} reuses the pretrained continuous latent prior while learning only how to translate internal VQ-domain features into effective denoising guidance.
Although training uses VQ-domain features extracted from ground-truth images, inference obtains the same type of features from AR-generated token sequences through the original tokenizer interface, as discussed in Sec.~\ref{subsec:integration}.

\begin{figure}[tbp]
    \centering
    \includegraphics[width=\linewidth]{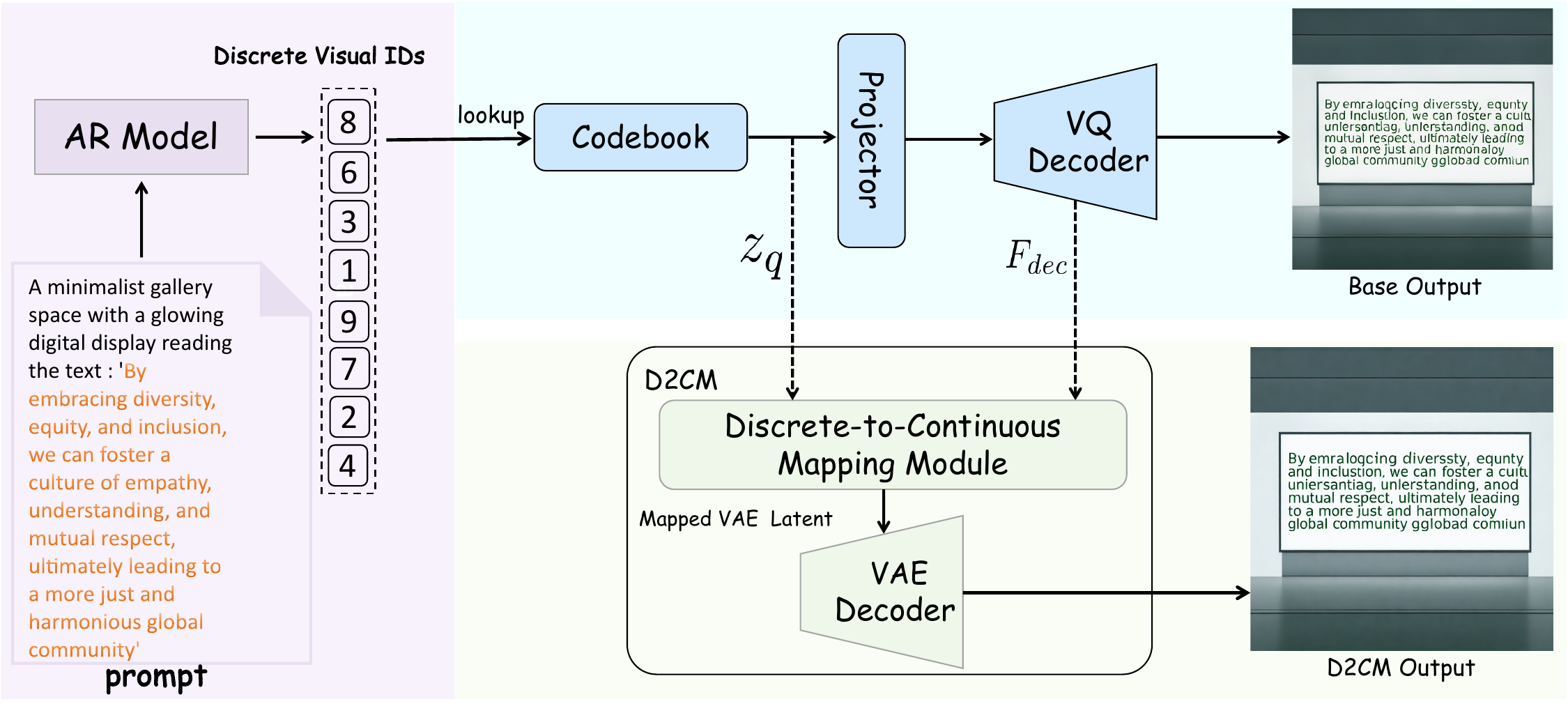}
    \caption{
\textbf{Plug-and-play integration of \ModelName{} into VQ-based AR generation.}
\ModelName{} is inserted after AR token prediction without modifying the AR model, token IDs, codebook, projector, or VQ decoder.
It reuses the internal VQ-domain features $z_q$ and $F_{dec}$ from the original decoding path to perform discrete-to-continuous latent mapping, producing a mapped VAE latent for final reconstruction by the frozen VAE decoder.
}
    \label{fig:ar_integration}
\end{figure}
\subsection{Plug-and-Play Integration into AR Pipelines}
\label{subsec:integration}

Fig.~\ref{fig:ar_integration} illustrates the inference-time integration of \ModelName{} into a VQ-based AR generation pipeline.
The AR model generates discrete visual token IDs using its original sampling procedure, and these tokens are processed by the original VQ decoding path, from which we extract the codebook-level quantized latent $z_q$ and decoder-level feature $F_{dec}$.
Without modifying the AR output or tokenizer interface, \ModelName{} constructs the VQ-domain condition $C_{vq}$ from these feature levels and guides latent-space denoising to produce a mapped VAE latent $\hat{z}_c$, which is decoded by the frozen VAE decoder.

This integration is plug-and-play because the original AR interface is preserved.
\ModelName{} does not modify the predicted token IDs, tokenizer vocabulary, codebook embedding space, or AR backbone.
It operates after token prediction and uses features already produced by the original VQ decoding path.
Although training constructs VQ-domain conditions from ground-truth images, inference obtains the same type of conditions from AR-generated token sequences through the original tokenizer interface.
Existing AR backbones can therefore be used without retraining, provided that they use the same VQ tokenizer or a compatible tokenizer interface.
For a different VQ tokenizer interface, only a tokenizer-specific \ModelName{} mapping branch needs to be trained, while the corresponding AR backbone remains unchanged.
During deployment, the VQ tokenizer, denoising U-Net, and VAE decoder are used without modification.

\section{Experiments}
\label{sec:experiments}
\subsection{Experimental Setup}
\label{subsec:implementation}
\begin{figure}[t]
    \centering
    \includegraphics[width=\linewidth]{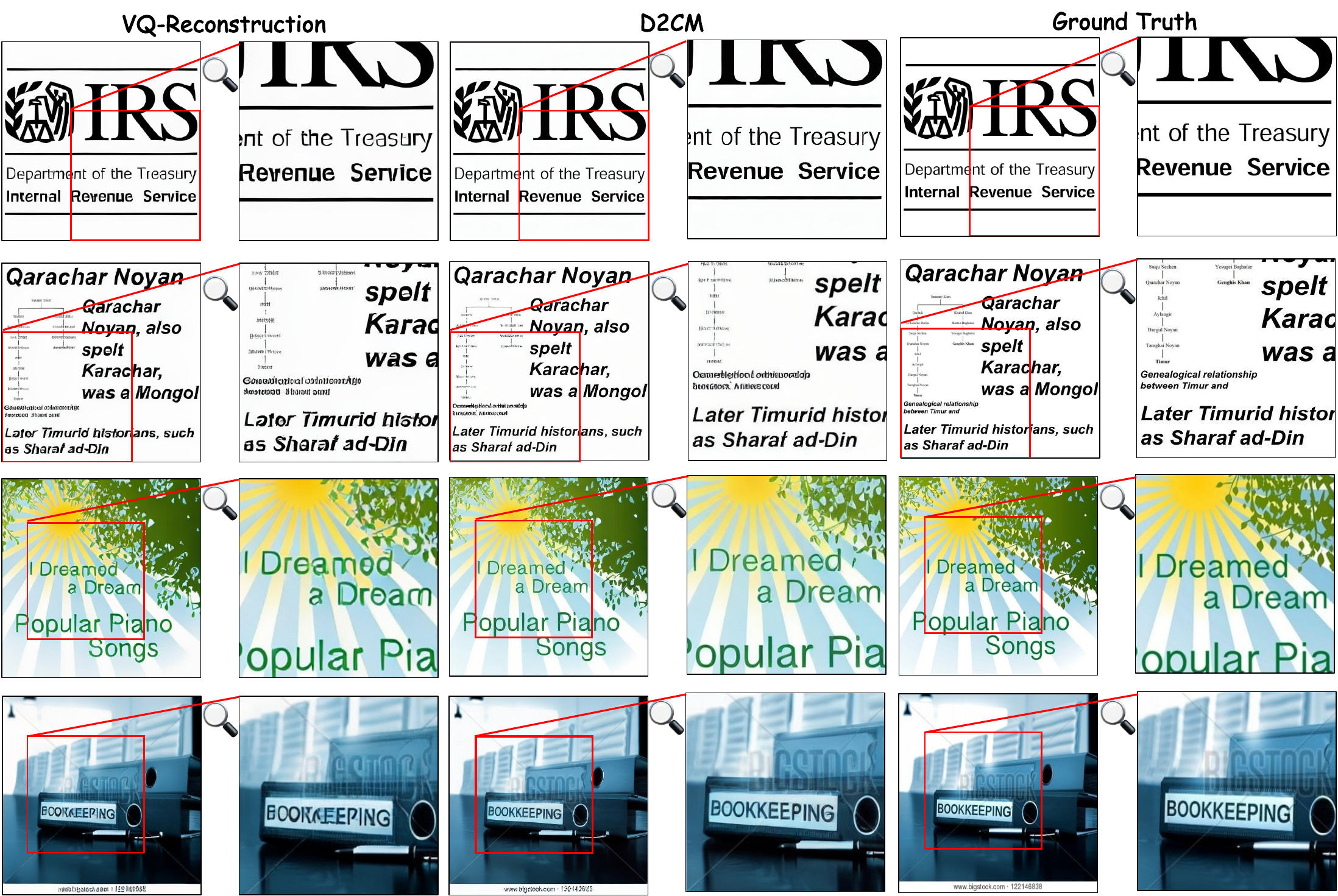}
    \caption{
\textbf{Qualitative reconstruction results.}
\ModelName{} preserves clearer text structures and finer local details than the original VQ reconstruction.
}
\label{fig:qualitative_reconstruction}
\end{figure}
Discrete-to-Continuous Latent Mapping (\ModelName{}) is implemented on a ControlNet-style architecture~\cite{zhang2023adding} built upon Stable Diffusion v1.5 (SD~1.5)~\cite{rombach2022high}, which performs denoising in the latent space of an autoencoder.
We use the SD~1.5 VAE as the continuous latent autoencoder and the SD~1.5 U-Net as the denoising backbone.
VQ-domain conditions are injected through the ControlNet residual pathway. 
The ControlNet encoder is initialized from the corresponding encoder-side weights of the pretrained SD~1.5 U-Net, while the multi-level VQ feature fusion module is randomly initialized. 
Following ControlNet, all lateral control connections use zero-initialized convolutions for stable training. 
Only the multi-level VQ feature fusion module and the ControlNet encoder are updated; 
the VQ tokenizer, SD~1.5 VAE, and denoising U-Net remain frozen; AR backbones are never updated.

\ModelName{} is trained in a self-reconstruction setting on Mario-10M, an OCR-annotated text-image dataset from TextDiffuser~\cite{chen2023textdiffuser}. 
To prevent data leakage, we remove samples overlapping with AnyText-Benchmark and sample 5M images for training~\cite{tuo2024anytext}. 
For each image, the frozen VQ tokenizer provides codebook-level quantized representations and decoder-level features, while the frozen SD~1.5 VAE encoder provides the target continuous latent using the fixed Stable Diffusion scaling factor of 0.18215.
We train at $512 \times 512$ resolution for one epoch with a global batch size of 4, using AdamW with $\beta_1=0.9$, $\beta_2=0.999$, and a learning rate of $1 \times 10^{-5}$ on 8 NVIDIA V100 32GB GPUs. 
Unless otherwise specified, \ModelName{} is applied to resolution-consistent VQ-domain features and diffusion latents for native reconstruction at 256, 384, 512, and 1024 resolutions, using deterministic DDIM sampling with $T=50$ steps and $\eta=0$.

We evaluate \ModelName{} in both AR generation and direct reconstruction settings.
For AR generation, \ModelName{} is applied to Janus Pro~\cite{chen2025januspro}, TAR~\cite{han2025tar}, and Lumina-mGPT~\cite{liu2024luminamgpt} with their original visual tokenizers.
Specifically, Janus Pro and TAR use LlamaGenVQ, the VQ tokenizer released with LlamaGen~\cite{sun2024llamagen}, using the official \texttt{vq\_ds16\_t2i} checkpoint, while Lumina-mGPT uses the Chameleon visual tokenizer, denoted as ChameleonVQ~\cite{chameleon2024}.
This setting keeps the AR backbone, token IDs, tokenizer vocabulary, and token space unchanged, while training the mapping branch for the corresponding VQ tokenizer interface.

For direct reconstruction, we compare the two visual tokenizers, LlamaGenVQ and ChameleonVQ, with their \ModelName{}-equipped counterparts to evaluate tokenizer-side reconstruction improvement.
Results are reported on AnyText-Benchmark~\cite{tuo2024anytext}, Mario-Eval~\cite{chen2023textdiffuser}, and the TextAtlas benchmark~\cite{wang2025textatlas5m}, which includes StyledTextVisionBlend, StyledTextSynth, and TextScenesHQ, across 256--1024 resolutions.
OCR Accuracy and F1 are computed with the same PaddleOCR 3.3.0 pipeline~\cite{cui2025paddleocr}, including identical normalization, matching, and aggregation rules.
SSIM and LPIPS are reported for reconstruction benchmarks.
For LongText~\cite{geng2025xomni} and CVTG-2K~\cite{tai2025textcrafter}, we follow the official scripts or metric definitions.

\begin{table*}[t]
    \centering
    \caption{
\textbf{Quantitative comparison of text rendering performance on general VQ-based AR models.}
Results are reported in the format of ``Baseline / \textbf{+\ModelName{} (Ours)}'' to show the effect of applying \ModelName{} to the original AR outputs.
Acc. and F1 denote OCR Accuracy and OCR F1 score, respectively.
}
    \label{tab:comparison}

    \small
    \setlength{\tabcolsep}{2.5pt}
    \renewcommand{\arraystretch}{1.1}

    \resizebox{\textwidth}{!}{%
    \begin{tabular}{lcccccccccc}
        \toprule
        \textbf{Model} & \textbf{Size} & \textbf{Res} &
        \multicolumn{2}{c}{\textbf{AnyText-Bench}} &
        \multicolumn{2}{c}{\textbf{Mario-Eval}} &
        \multicolumn{1}{c}{\textbf{LongText}} &
        \multicolumn{3}{c}{\textbf{CVTG-2K}} \\
        
        \cmidrule(lr){4-5} \cmidrule(lr){6-7} \cmidrule(lr){8-8} \cmidrule(lr){9-11}
        
        & & & \textbf{Acc.}$\uparrow$ & \textbf{F1}$\uparrow$
        & \textbf{Acc.}$\uparrow$ & \textbf{F1}$\uparrow$
        & \textbf{Acc.}$\uparrow$
        & \textbf{Acc.}$\uparrow$ & \textbf{NED}$\uparrow$ & \textbf{CLIP}$\uparrow$ \\
        
        \midrule
        
        \multicolumn{11}{c}{\textit{LlamaGen Tokenizer}} \\
        \midrule
        
        Janus Pro & 1B & 384
        & 1.70 / \textbf{1.98}
        & 2.45 / \textbf{2.58}
        & 1.35 / \textbf{1.57}
        & 1.71 / \textbf{1.88}
        & 0.25 / \textbf{4.12}
        & 0.15 / \textbf{0.16}
        & 13.24 / \textbf{14.95}
        & 0.47 / \textbf{0.49} \\
        
        Janus Pro & 7B & 384
        & 8.01 / \textbf{9.52}
        & 11.07 / \textbf{12.24}
        & 5.86 / \textbf{7.21}
        & 5.08 / \textbf{5.54}
        & 0.39 / \textbf{1.15}
        & 1.54 / \textbf{1.89}
        & 19.76 / \textbf{21.37}
        & 0.59 / \textbf{0.60} \\
        
        \midrule
        
        TAR & 1.5B & 512
        & 13.57 / \textbf{14.22}
        & 16.34 / \textbf{16.38}
        & 9.68 / \textbf{10.04}
        & 9.85 / \textbf{9.72}
        & 3.39 / \textbf{3.97}
        & 3.18 / \textbf{3.67}
        & 26.04 / \textbf{28.73}
        & 0.68 / \textbf{0.68} \\
        
        TAR & 7B & 512
        & 30.71 / \textbf{32.05}
        & 36.64 / \textbf{37.43}
        & 29.65 / \textbf{29.92}
        & 27.55 / \textbf{27.03}
        & 6.85 / \textbf{7.15}
        & 15.23 / \textbf{17.82}
        & 46.16 / \textbf{49.75}
        & 0.75 / \textbf{0.74} \\
        
        TAR & 1.5B & 1024
        & 13.00 / \textbf{13.52}
        & 14.47 / \textbf{14.47}
        & 10.05 / \textbf{10.76}
        & 9.81 / \textbf{9.73}
        & 4.27 / \textbf{4.31}
        & 3.87 / \textbf{4.28}
        & 32.28 / \textbf{34.05}
        & 0.68 / \textbf{0.69} \\
        
        TAR & 7B & 1024
        & 28.05 / \textbf{28.40}
        & 27.69 / \textbf{27.81}
        & 28.79 / \textbf{29.05}
        & 27.43 / \textbf{27.51}
        & 6.15 / \textbf{5.91}
        & 16.58 / \textbf{17.40}
        & 52.85 / \textbf{53.80}
        & 0.75 / \textbf{0.75} \\
        
        \midrule

        \multicolumn{11}{c}{\textit{Chameleon Tokenizer}} \\
        \midrule
        
        Lumina-mGPT & 7B & 512
        & 1.62 / \textbf{1.81}
        & 2.28 / \textbf{2.43}
        & 0.25 / \textbf{0.29}
        & 0.45 / \textbf{0.52}
        & 0.16 / \textbf{0.34}
        & 0.10 / \textbf{0.11}
        & 13.05 / \textbf{14.01}
        & 0.65 / \textbf{0.65} \\
        
        \bottomrule
    \end{tabular}%
    }
\end{table*}
\begin{table*}[t]
    \centering
    \footnotesize
    \setlength{\tabcolsep}{3pt}
    \renewcommand{\arraystretch}{1.1}

    \caption{\textbf{Quantitative comparison on text-specific VQ-based AR models across TextAtlasEval benchmarks.}
Results are reported as ``Baseline / \textbf{+\ModelName{} (Ours)}'', where \ModelName{} is applied to the original AR outputs without changing the AR backbone or tokenizer.
The asterisk (*) denotes AR models fine-tuned on the TextAtlas training split, with evaluation images excluded from fine-tuning.
}
    \label{tab:comparison_fixed}

    \resizebox{\textwidth}{!}{
    \begin{tabular}{lccccccccccc}
        \toprule

        \textbf{Model} & \textbf{Size} & \textbf{Res} & 
        \multicolumn{3}{c}{\textbf{StyledTextVisionBlend}} & 
        \multicolumn{3}{c}{\textbf{StyledTextSynth}} & 
        \multicolumn{3}{c}{\textbf{TextScenesHQ}} \\
        
        \cmidrule(lr){4-6} \cmidrule(lr){7-9} \cmidrule(lr){10-12}
        
        & & 
        & \textbf{Acc.}$\uparrow$ & \textbf{F1}$\uparrow$ & \textbf{CER.}$\downarrow$
        & \textbf{Acc.}$\uparrow$ & \textbf{F1}$\uparrow$ & \textbf{CER.}$\downarrow$
        & \textbf{Acc.}$\uparrow$ & \textbf{F1}$\uparrow$ & \textbf{CER.}$\downarrow$ \\
        
        \midrule
        
        Janus Pro* & 1B & 512
        & 56.62 / \textbf{80.10}
        & 59.43 / \textbf{80.69}
        & 0.27 / \textbf{0.10}
        & 2.85 / \textbf{9.10}
        & 4.23 / \textbf{11.50}
        & 0.79 / \textbf{0.72}
        & 0.92 / \textbf{1.27}
        & 1.63 / \textbf{2.11}
        & 0.89 / \textbf{0.86} \\
        
        Janus Pro* & 1B & 1024
        & 61.72 / \textbf{72.59}
        & 63.39 / \textbf{74.53}
        & 0.23 / \textbf{0.17}
        & 36.19 / \textbf{49.30}
        & 37.68 / \textbf{51.73}
        & 0.46 / \textbf{0.35}
        & 4.32 / \textbf{6.19}
        & 6.65 / \textbf{7.33}
        & 0.82 / \textbf{0.80} \\

        Lumina-mGPT* & 7B & 512
        & 48.85 / \textbf{60.18}
        & 50.17 / \textbf{63.56}
        & 0.33 / \textbf{0.27}
        & 4.29 / \textbf{10.16}
        & 5.12 / \textbf{11.34}
        & 0.77 / \textbf{0.71}
        & 3.15 / \textbf{4.09}
        & 3.95 / \textbf{5.13}
        & 0.83 / \textbf{0.81} \\

        Lumina-mGPT* & 7B & 1024
        & 62.27 / \textbf{75.14}
        & 65.89 / \textbf{78.45}
        & 0.22 / \textbf{0.15}
        & 35.72 / \textbf{50.06}
        & 38.11 / \textbf{54.92}
        & 0.42 / \textbf{0.33}
        & 7.84 / \textbf{10.26}
        & 8.95 / \textbf{11.52}
        & 0.80 / \textbf{0.79} \\
        
        \bottomrule
    \end{tabular}
    }
\end{table*}
\subsection{Main Results on Text-to-Image Generation}
\label{subsec:main_t2i}

Table~\ref{tab:comparison} evaluates \ModelName{} across multiple AR backbones, VQ tokenizers, benchmarks, and resolutions. 
On general AR models, Table~\ref{tab:comparison} shows that applying \ModelName{} to the AR outputs generally improves OCR-oriented text rendering metrics across AnyText-Bench, Mario-Eval, LongText, and CVTG-2K.
For example, on TAR-7B at $512$ resolution, \ModelName{} improves AnyText-Bench Accuracy from \textbf{30.71\% to 32.05\% (+1.34 points)} and F1 from \textbf{36.64\% to 37.43\% (+0.79 points)}. 
The gains are observed across different model sizes, tokenizer interfaces, and resolutions, including both $512$ and $1024$ settings. 
These results show that \ModelName{} delivers reconstruction-side gains across different AR backbones and resolutions from $384$ to $1024$, indicating that the improvement is not tied to a specific model or benchmark.

Table~\ref{tab:comparison_fixed} further evaluates \ModelName{} on text-specific AR models fine-tuned on the text-rich TextAtlas dataset. 
Compared with the general AR setting, \ModelName{} brings substantially larger gains across StyledTextVisionBlend, StyledTextSynth, and TextScenesHQ. 
For instance, on Janus Pro at $512$ resolution, \ModelName{} improves Accuracy on StyledTextVisionBlend from \textbf{56.62\% to 80.10\% (+23.48 points)} and reduces CER from \textbf{0.27 to 0.10}. 
On Lumina-mGPT at $1024$ resolution, \ModelName{} improves Accuracy on StyledTextSynth from \textbf{35.72\% to 50.06\% (+14.34 points)} and F1 from \textbf{38.11\% to 54.92\% (+16.81 points)}. 
The larger gains in this text-specific setting indicate that \ModelName{} benefits more from stronger upstream AR models with better text-aware generation ability.
\begin{table*}[t]
\centering
\caption{
\textbf{Text-image reconstruction comparison on AnyText-Benchmark and Mario-Eval.}
This setting evaluates tokenizer-side reconstruction quality across different visual tokenizers.
Gray rows denote applying \ModelName{} to the corresponding original tokenizer.
SSIM and LPIPS are multiplied by 100 for readability.
}
\label{tab:reconstruction_part1}

\scriptsize
\setlength{\tabcolsep}{4pt}
\renewcommand{\arraystretch}{1.1}

\resizebox{\textwidth}{!}{
\begin{tabular}{lccccccccc}
\toprule
\textbf{Model} & \textbf{Data} & \multicolumn{4}{c}{\textbf{AnyText-Benchmark}} & \multicolumn{4}{c}{\textbf{Mario-Eval}} \\
\cmidrule(lr){3-6} \cmidrule(lr){7-10}
 &  & \textbf{Acc.}$\uparrow$ & \textbf{F1}$\uparrow$ & \textbf{SSIM}$\uparrow$ & \textbf{LPIPS}$\downarrow$ 
 & \textbf{Acc.}$\uparrow$ & \textbf{F1}$\uparrow$ & \textbf{SSIM}$\uparrow$ & \textbf{LPIPS}$\downarrow$ \\
\midrule

\multicolumn{10}{c}{\textit{Low Resolution (256)}} \\
\midrule
LlamaGenVQ & 50M 
& 20.57 & 27.52 & 74.51 & 11.71 
& 21.54 & 23.97 & 72.28 & 13.01 \\
\rowcolor{gray!15}
\quad + \ModelName{} (Ours) & 5M 
& 26.77 & 33.26 & 75.48 & 10.19 
& 29.38 & 29.50 & 73.05 & 12.26 \\

ChameleonVQ & -- 
& 15.51 & 19.80 & 71.58 & 10.68 
& 15.51 & 19.80 & 59.69 & 21.42 \\
\rowcolor{gray!15}
\quad + \ModelName{} (Ours) & 5M 
& 23.71 & 31.25 & 70.12 & 11.13 
& 21.95 & 25.76 & 61.03 & 20.65 \\

TA-Tok & 200M 
& 15.99 & 21.66 & 57.51 & 19.53 
& 18.38 & 20.51 & 54.87 & 21.32 \\

UniTok & 1.28B 
& 62.53 & 68.49 & 90.28 & 3.23 
& 70.86 & 57.26 & 89.18 & 3.60 \\

\midrule
\multicolumn{10}{c}{\textit{High Resolution (512)}} \\
\midrule
LlamaGenVQ & 50M 
& 57.26 & 63.87 & 80.96 & 7.65 
& 58.59 & 50.70 & 81.18 & 7.15 \\
\rowcolor{gray!15}
\quad + \ModelName{} (Ours) & 5M 
& 64.17 & 68.92 & 82.18 & 6.25 
& 64.72 & 52.85 & 80.67 & 6.94 \\

ChameleonVQ & -- 
& 51.72 & 56.86 & 80.58 & 7.97 
& 53.17 & 44.82 & 78.22 & 9.26 \\
\rowcolor{gray!15}
\quad + \ModelName{} (Ours) & 5M 
& 57.59 & 62.18 & 81.63 & 7.11 
& 60.37 & 48.83 & 79.37 & 8.82 \\

TA-Tok & 200M 
& 38.69 & 43.96 & 57.43 & 25.05 
& 45.80 & 39.24 & 55.52 & 27.34 \\
UniTok & 1.28B 
& 79.05 & 81.14 & 91.60 & 2.83 
& 75.26 & 54.08 & 91.12 & 3.17 \\
\bottomrule
\end{tabular}
}
\end{table*}
\begin{table*}[t]
    \centering
    \caption{\textbf{Comparison of text-image reconstruction performance on the StyledTextVisionBlend, StyledTextSynth, and TextScenesHQ benchmarks.}}
    \label{tab:reconstruction_part2}
    
    \scriptsize
    \setlength{\tabcolsep}{3pt}
    \renewcommand{\arraystretch}{1.1}

    \resizebox{\textwidth}{!}{
    \begin{tabular}{lccccccccccccc}
        \toprule
        
        \textbf{Model} & \textbf{Data} &
        \multicolumn{4}{c}{\textbf{StyledTextVisionBlend}} &
        \multicolumn{4}{c}{\textbf{StyledTextSynth}} &
        \multicolumn{4}{c}{\textbf{TextScenesHQ}} \\
        
        \cmidrule(lr){3-6} \cmidrule(lr){7-10} \cmidrule(lr){11-14}
        
        & 
        & \textbf{Acc.}$\uparrow$ & \textbf{F1}$\uparrow$ & \textbf{SSIM}$\uparrow$ & \textbf{LPIPS}$\downarrow$
        & \textbf{Acc.}$\uparrow$ & \textbf{F1}$\uparrow$ & \textbf{SSIM}$\uparrow$ & \textbf{LPIPS}$\downarrow$
        & \textbf{Acc.}$\uparrow$ & \textbf{F1}$\uparrow$ & \textbf{SSIM}$\uparrow$ & \textbf{LPIPS}$\downarrow$ \\
        
        \midrule
        
        \multicolumn{14}{c}{\textit{Low Resolution (512)}} \\
        \midrule
        
        LlamaGenVQ & 50M
        & 68.52 & 72.72 & 82.54 & 7.59
        & 2.56 & 4.01 & 68.92 & 10.96
        & 8.15 & 12.33 & 72.57 & 10.30 \\
        
        \rowcolor{gray!15}
        \hspace{1em}+ \ModelName{} (Ours) & 5M
        & 81.50 & 83.81 & 82.64 & 7.57
        & 7.38 & 9.82 & 69.05 & 10.13
        & 12.86 & 15.94 & 71.69 & 9.68 \\
        
        ChameleonVQ & --
        & 59.54 & 62.02 & 81.34 & 8.15
        & 3.24 & 4.37 & 71.63 & 10.87
        & 6.28 & 8.69 & 67.81 & 11.50 \\
        
        \rowcolor{gray!15}
        \hspace{1em}+ \ModelName{} (Ours) & 5M
        & 75.33 & 77.61 & 81.60 & 8.01
        & 6.93 & 6.71 & 72.71 & 10.24
        & 10.16 & 12.38 & 69.85 & 11.14 \\
        
        TA-Tok & 200M
        & 30.58 & 34.84 & 58.12 & 23.30
        & 0.90 & 1.57 & 39.58 & 35.88
        & 4.10 & 6.44 & 43.44 & 34.35 \\
        
        UniTok & 1.28B
        & 84.64 & 87.36 & 91.02 & 3.21
        & 60.27 & 66.50 & 85.88 & 4.61
        & 43.12 & 48.36 & 86.53 & 4.84 \\
        
        \midrule
        
        \multicolumn{14}{c}{\textit{High Resolution (1024)}} \\
        \midrule
        
        LlamaGenVQ & 50M
        & 83.34 & 86.99 & 82.78 & 9.23
        & 53.14 & 57.85 & 73.56 & 8.95
        & 27.45 & 34.28 & 78.17 & 10.25 \\
        
        \rowcolor{gray!15}
        \hspace{1em}+ \ModelName{} (Ours) & 5M
        & 85.89 & 87.96 & 84.23 & 9.04
        & 63.75 & 68.59 & 74.58 & 10.91
        & 34.84 & 39.84 & 77.76 & 11.37 \\
        
        ChameleonVQ & --
        & 80.92 & 84.85 & 82.38 & 9.97
        & 36.15 & 40.61 & 71.63 & 10.86
        & 22.94 & 27.86 & 82.37 & 9.73 \\
        
        \rowcolor{gray!15}
        \hspace{1em}+ \ModelName{} (Ours) & 5M
        & 83.61 & 86.37 & 82.26 & 9.96
        & 53.43 & 57.78 & 72.72 & 10.45
        & 29.50 & 34.22 & 82.26 & 9.57 \\
        
        TA-Tok & 200M
        & 24.37 & 26.10 & 61.70 & 32.51
        & 3.27 & 2.98 & 38.47 & 39.44
        & 5.23 & 7.08 & 47.99 & 44.76 \\
        
        UniTok & 1.28B
        & 87.37 & 88.41 & 95.83 & 1.98
        & 84.32 & 87.03 & 84.93 & 4.69
        & 56.08 & 58.06 & 90.37 & 4.56 \\
        
        \bottomrule
    \end{tabular}
    }
\end{table*}
\begin{figure}[t]
    \centering
    \includegraphics[width=\linewidth]{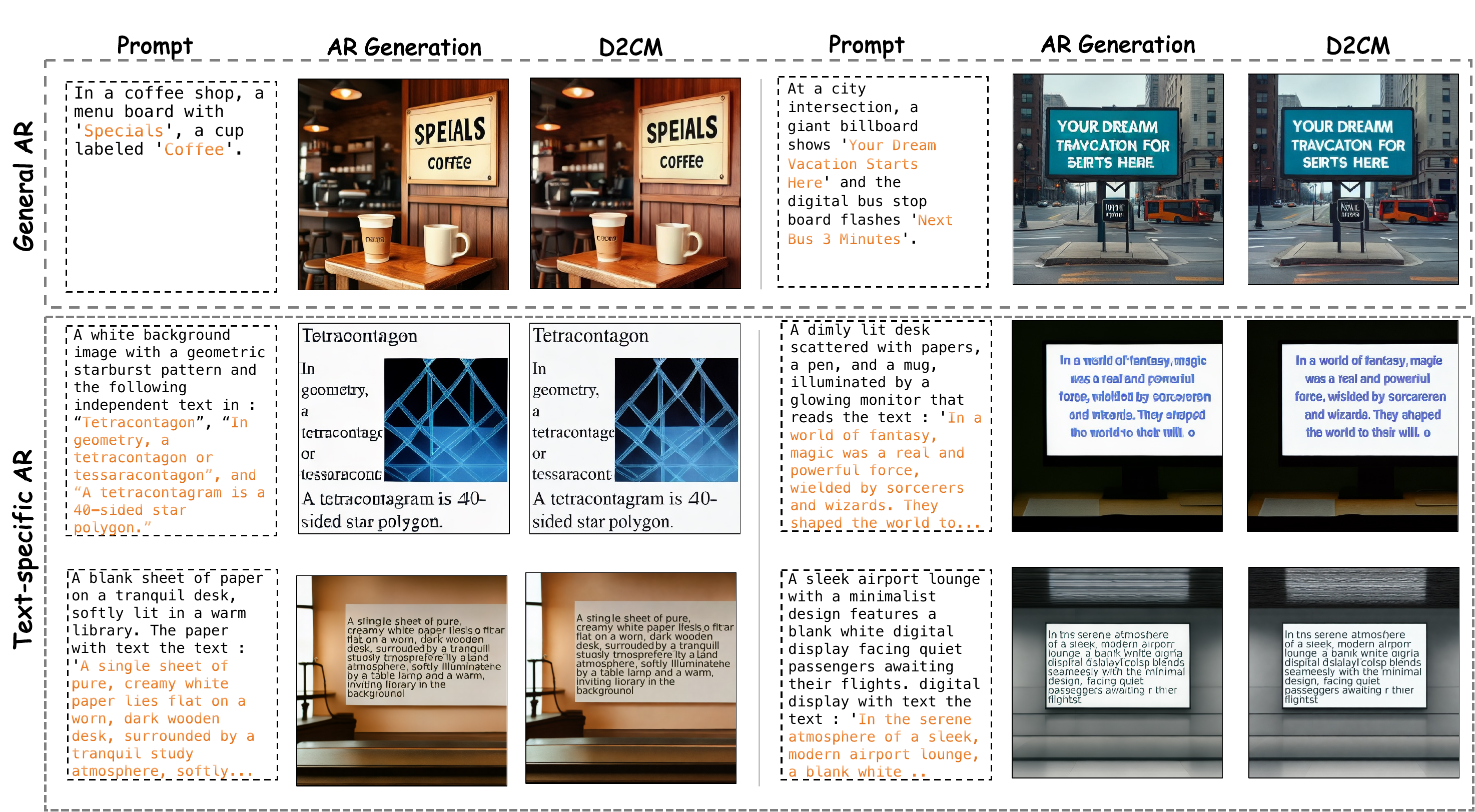}
    \caption{\textbf{Qualitative generation results of AR models.} General AR uses TAR-7B at 512 resolution, while text-specific AR uses Janus Pro* 1B 512 (mid) and Lumina-mGPT* 7B 1024 (below). Please zoom in for better visualization of text details.
}
    \label{fig:result2}
\end{figure}
\subsection{Main Results on Text-Image Reconstruction}
\label{subsec:main_recon}

Tables~\ref{tab:reconstruction_part1} and~\ref{tab:reconstruction_part2} evaluate \ModelName{} in the direct reconstruction setting.
Across LlamaGenVQ and ChameleonVQ, \ModelName{} improves OCR-oriented metrics over the original tokenizer outputs across different resolutions and benchmarks, while keeping perceptual metrics comparable.
For example, on AnyText-Benchmark at $512$ resolution, \ModelName{} improves LlamaGenVQ Accuracy from \textbf{57.26\% to 64.17\%} and F1 from \textbf{63.87\% to 68.92\%}.
The gains are more evident on text-rich benchmarks, where small local distortions, such as broken strokes, shifted boundaries, and blurred contours, directly affect readability.
This is clearly reflected on the text-rich StyledTextVisionBlend benchmark at $512$ resolution, where \ModelName{} improves LlamaGenVQ Accuracy from \textbf{68.52\% to 81.50\% (+12.98 points)} and F1 from \textbf{72.72\% to 83.81\% (+11.09 points)}.
Similar improvements are also observed for ChameleonVQ and at higher resolutions, including the $1024$ setting, showing that the gains hold across different tokenizer interfaces, resolutions, and reconstruction benchmarks.

Compared with larger-scale tokenizer baselines such as TA-Tok and UniTok, which are trained on 200M and 1.28B images, respectively, \ModelName{} trains only the post-hoc mapping branch on 5M images while reusing a frozen pretrained latent diffusion prior.
For example, on AnyText-Benchmark at $512$ resolution, LlamaGenVQ+\ModelName{} achieves \textbf{64.17\%} Accuracy, outperforming TA-Tok with \textbf{38.69\%} Accuracy and reducing the gap to UniTok from \textbf{21.79} points to \textbf{14.88} points.
On the text-rich StyledTextVisionBlend benchmark at $512$ resolution, LlamaGenVQ+\ModelName{} reaches \textbf{81.50\%} Accuracy, approaching UniTok with \textbf{84.64\%} Accuracy and reducing the gap from \textbf{16.12} points to only \textbf{3.14} points.
Although UniTok still achieves higher absolute performance in several settings, these results show that \textbf{\ModelName{} narrows the reconstruction gap to larger-scale tokenizer baselines while preserving the original tokenizer interface and training only a post-hoc mapping branch.}

\subsection{Ablation Studies}
\label{subsec:ablation}
\paragraph{Effect of Multi-level VQ Conditioning.}
We first ablate the conditioning sources to verify whether both internal VQ-domain features are necessary for stable and faithful reconstruction.
Table~\ref{tab:ablation_condition} examines the effect of the two VQ conditioning components used to construct $C_{vq}$: the codebook-level quantized latent $z_q$ and the decoder-level feature $F_{dec}$.
The variant without $F_{dec}$, which uses only $z_q$, does not yield spatially coherent outputs under the same training and inference protocol, so we report it as a stability observation rather than a quantitative baseline.
This behavior is consistent with the role of $F_{dec}$: the codebook-level latent preserves token identity, but it lacks dense decoder-side spatial cues needed to anchor the denoising trajectory.
We therefore focus the quantitative comparison on the baseline, the variant without $z_q$, and the full multi-level condition.

The variant without $z_q$, which uses only $F_{dec}$, improves OCR-based metrics and LPIPS over the baseline on both AnyText-Benchmark and Mario-Eval, showing that decoder features provide useful spatial cues for reconstruction. 
However, this variant lacks the codebook-level semantic constraint provided by $z_q$, and its OCR Accuracy and F1 remain lower than those of the full model. 
When $z_q$ and $F_{dec}$ are used together, \ModelName{} achieves the best OCR-based results on both benchmarks. 
Compared with the variant without $z_q$, the full model improves Accuracy from \textbf{61.23\% to 64.17\% (+2.94 points)} on AnyText-Benchmark and from \textbf{61.84\% to 64.72\% (+2.88 points)} on Mario-Eval. 
These results suggest the complementarity of the two VQ conditioning components: $F_{dec}$ provides dense decoder-side cues for stable reconstruction, while $z_q$ adds codebook-level constraints that further improve text fidelity.
\begin{table*}[t]
    \centering
    \caption{
\textbf{Ablation study on multi-level VQ conditioning across AnyText-Benchmark and Mario-Eval.}
The $z_q$-only variant is reported as a stability observation rather than a quantitative baseline, because it fails to produce spatially coherent outputs under the same training and inference protocol.
The best results among quantitatively evaluable variants are shown in \textbf{bold}.
}
    \label{tab:ablation_condition}

    \resizebox{\textwidth}{!}{
    \begin{tabular}{lcc cccc cccc} 
        \toprule
        & 
        \multicolumn{2}{c}{\textbf{Conditions}} & 
        \multicolumn{4}{c}{\textbf{AnyText-Benchmark}} & 
        \multicolumn{4}{c}{\textbf{Mario-Eval}} \\       
        
        \cmidrule(lr){2-3} \cmidrule(lr){4-7} \cmidrule(lr){8-11} 
        
        & Codebook-level Latent ($z_q$) & Decoder-level Feature ($F_{dec}$) 
        & Acc.$\uparrow$ & F1$\uparrow$ & SSIM$\uparrow$ & LPIPS$\downarrow$ 
        & Acc.$\uparrow$ & F1$\uparrow$ & SSIM$\uparrow$ & LPIPS$\downarrow$ \\
        \midrule
        
        Baseline & - & - 
        & 57.26 & 63.87 & 80.96 & 7.65 
        & 58.59 & 50.70 & 81.18 & 7.15 \\
        
        \midrule
        
        \ModelName w/o $F_{dec}$ 
        & \ding{52} & \ding{56} 
        & \multicolumn{8}{c}{N/A} \\
        
        \ModelName w/o $z_q$ 
        & \ding{56} & \ding{52} 
        & 61.23 & 65.31 & 81.58 & 7.09 
        & 61.84 & 50.98 & 79.31 & 7.06 \\
        
        \midrule
        
        \rowcolor{gray!15} \textbf{\ModelName (Ours)} 
        & \ding{52} & \ding{52} 
        & \textbf{64.17} & \textbf{68.92} & \textbf{82.18} & \textbf{6.25} 
        & \textbf{64.72} & \textbf{52.85} & \textbf{80.67} & \textbf{6.94} \\
        
        \bottomrule
    \end{tabular}
    }
\end{table*}

\paragraph{Effect of the Conditioning Injection Design.}
\begin{table*}[t]
    \centering
    \caption{\textbf{Ablation study on the conditioning injection design across AnyText-Benchmark and Mario-Eval.} We compare direct VQ cross-attention with the ControlNet-style residual injection used in \ModelName. The best results among \ModelName variants are highlighted in \textbf{bold}.}
    \label{tab:conditioning_design}
    
    \resizebox{\textwidth}{!}{
    \begin{tabular}{lcccc cccc}
        \toprule
        
        \textbf{Injection Design} & 
        \multicolumn{4}{c}{\textbf{AnyText-Benchmark}} & 
        \multicolumn{4}{c}{\textbf{Mario-Eval}} \\
        
        \cmidrule(lr){2-5} \cmidrule(lr){6-9}
        
        & Acc.$\uparrow$ & F1$\uparrow$ & SSIM$\uparrow$ & LPIPS$\downarrow$
        & Acc.$\uparrow$ & F1$\uparrow$ & SSIM$\uparrow$ & LPIPS$\downarrow$ \\
        
        \midrule
        
        Baseline & 57.26 & 63.87 & 80.96 & 7.65 & 58.59 & 50.70 & 81.18 & 7.15 \\
        
        Direct VQ Cross-Attn & 0.99 & 1.45 & 48.55 & 48.98 & 0.25 & 0.27 & 45.38 & 49.14 \\
        
        \rowcolor{gray!15}
        \textbf{\ModelName (Ours)} & \textbf{64.17} & \textbf{68.92} & \textbf{82.18} & \textbf{6.25} & \textbf{64.72} & \textbf{52.85} & \textbf{80.67} & \textbf{6.94} \\
        
        \bottomrule
    \end{tabular}
    }
    
\end{table*}
To isolate the effect of the conditioning injection mechanism, we compare \ModelName{} with a direct VQ cross-attention baseline. 
This baseline uses the same internal VQ-domain features as \ModelName{}, but injects them into the denoising U-Net through cross-attention rather than ControlNet-style spatial residual controls.
As shown in Table~\ref{tab:conditioning_design}, direct VQ cross-attention performs substantially worse than both the baseline and \ModelName{}, despite using the same VQ-domain information.
This result indicates that the effectiveness of discrete-to-continuous latent mapping depends not only on the conditioning signal, but also on how the condition is injected into the denoising backbone.

\begin{figure}[t]
    \centering
    \includegraphics[width=\linewidth]{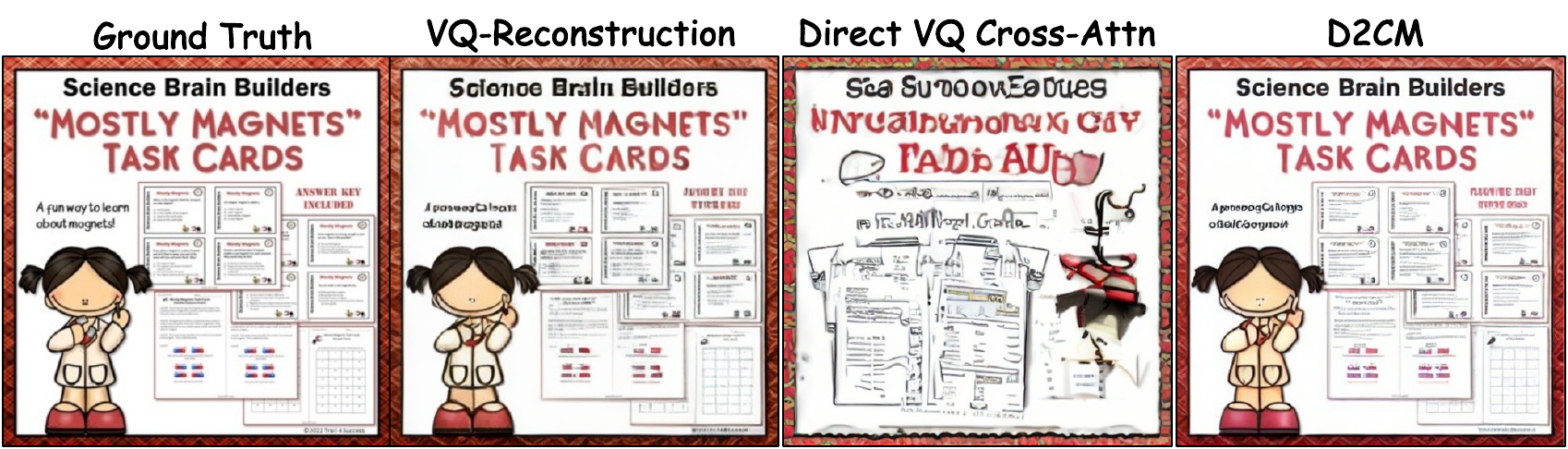}
    \caption{
\textbf{Qualitative ablation of conditioning injection.}
Compared with direct VQ cross-attention, \ModelName{} better preserves text layout, spatial structure, and visual fidelity.
}
    \label{fig:conditioning_design}
\end{figure}

\begin{figure}[t]
    \centering
    \includegraphics[width=\linewidth]{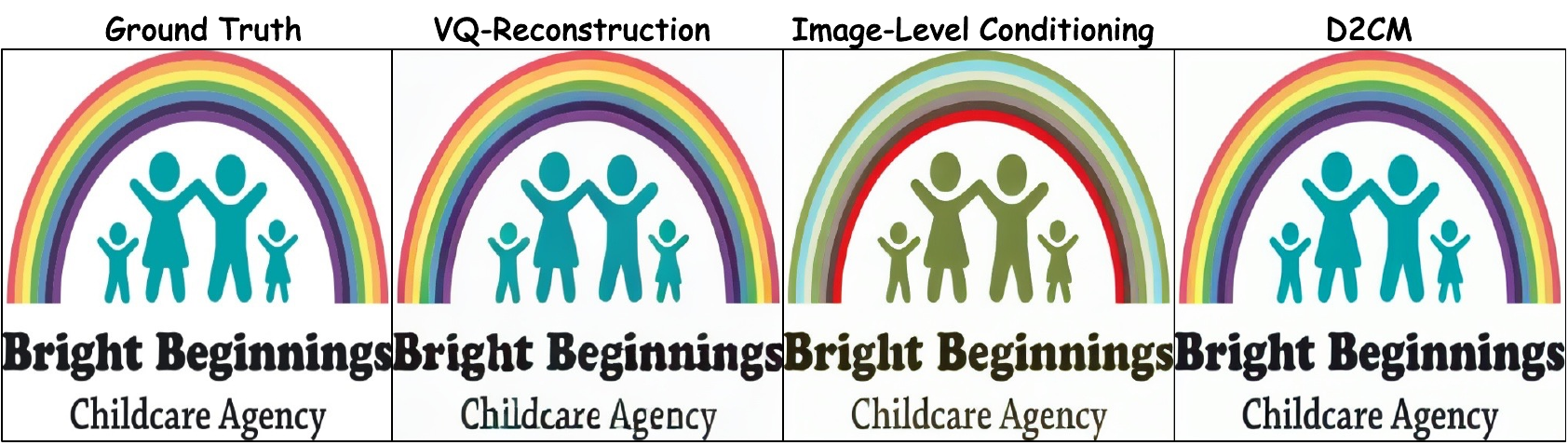}
    \caption{
\textbf{Qualitative comparison of conditioning signal forms.}
\ModelName{} avoids the color shifts caused by image-level conditioning and produces more faithful reconstruction.
}
    \label{fig:conditioning_signal_form}
\end{figure}

Direct cross-attention treats VQ-domain features as token-wise context, which weakens their spatial correspondence with the latent feature maps during denoising.
This mismatch can disrupt the pretrained diffusion prior and is especially harmful for text reconstruction, where small spatial shifts can break character strokes or distort boundaries. 
This effect is visually evident in Fig.~\ref{fig:conditioning_design}: direct VQ cross-attention produces severe layout corruption and illegible text, whereas \ModelName{} preserves much clearer text structure and overall spatial organization.
In contrast, \ModelName{} injects the fused VQ-domain condition through a ControlNet-style residual pathway, providing multi-scale spatial guidance while keeping the denoising U-Net frozen.
The results show that \textbf{structured residual injection is better suited to VQ-conditioned latent mapping than direct cross-attention}, supporting our design choice of using spatially aligned residual pathways for internal VQ conditions.
\paragraph{Effect of the Conditioning Signal Form.}
\begin{table*}[t]
    \centering
    \caption{\textbf{Ablation study on the conditioning signal form across AnyText-Benchmark and Mario-Eval.}
    We compare image-level conditioning using the VQ decoder output with the multi-level VQ-domain condition $C_{vq}$ used in \ModelName{}.
    The best results among \ModelName variants are highlighted in \textbf{bold}.}
    \label{tab:ablation_condition_form}
    
    \resizebox{\textwidth}{!}{
    \begin{tabular}{lcccc cccc}
        \toprule
        
        \textbf{Conditioning Signal} & 
        \multicolumn{4}{c}{\textbf{AnyText-Benchmark}} & 
        \multicolumn{4}{c}{\textbf{Mario-Eval}} \\
        
        \cmidrule(lr){2-5} \cmidrule(lr){6-9}
        
        & Acc.$\uparrow$ & F1$\uparrow$ & SSIM$\uparrow$ & LPIPS$\downarrow$
        & Acc.$\uparrow$ & F1$\uparrow$ & SSIM$\uparrow$ & LPIPS$\downarrow$ \\
        
        \midrule
        
        Baseline 
        & 57.26 & 63.87 & 80.96 & 7.65 
        & 58.59 & 50.70 & 81.18 & 7.15 \\
        
        Image-Level Conditioning 
        & 60.02 & 64.97 & 76.32 & 13.09 
        & 61.13 & 50.82 & 74.56 & 12.87 \\
        
        \rowcolor{gray!15}
        \ModelName (Ours) 
        & \textbf{64.17} & \textbf{68.92} & \textbf{82.18} & \textbf{6.25} 
        & \textbf{64.72} & \textbf{52.85} & \textbf{80.67} & \textbf{6.94} \\
        
        \bottomrule
    \end{tabular}

    }
\end{table*}
Beyond the injection mechanism, we further compare image-level conditioning from the final VQ-decoded image with multi-level VQ-domain conditioning from internal VQ-domain features.
As shown in Table~\ref{tab:ablation_condition_form}, image-level conditioning improves OCR Accuracy and F1 over the baseline on both AnyText-Benchmark and Mario-Eval, indicating that the VQ decoder output still contains useful text and layout cues. 
However, it remains clearly inferior to \ModelName, especially in perceptual quality. 
The VQ-decoded image mixes valid appearance information with quantization artifacts and decoder-side bias, making it an ambiguous pixel-level condition. 
This ambiguity is visually reflected in Fig.~\ref{fig:conditioning_signal_form}: image-level conditioning introduces noticeable color shifts and desaturation in the rainbow and foreground icons, whereas \ModelName{} better preserves the original colors, text layout, and visual fidelity.

In contrast, \ModelName{} relies on internal VQ-domain features rather than the final decoded image, constructing a multi-level condition for discrete-to-continuous latent mapping.
These features preserve codebook-level token identity and spatial structure without imposing the artifact-affected pixel-level appearance of the VQ-decoded image. 
As a result, \ModelName{} achieves better reconstruction quality and outperforms image-level conditioning on text-related and perceptual metrics. 
Compared with image-level conditioning, \ModelName{} improves AnyText-Benchmark Accuracy from \textbf{60.02\% to 64.17\% (+4.15 points)} and reduces LPIPS from \textbf{13.09 to 6.25 (-6.84)}. 
Together with the injection-design ablation, these results indicate that discrete-to-continuous latent mapping depends on both the conditioning signal and the injection pathway: \textbf{internal multi-level VQ-domain features provide more reliable guidance than the final decoded image}, while structured residual injection better preserves the spatial correspondence needed to guide the frozen denoising backbone.

\section{Discussion}
\label{sec:discussion}

We further analyze the behavior of Discrete-to-Continuous Latent Mapping (\ModelName{}) from three perspectives: efficiency, cross-resolution generalization,and out-of-distribution generalization.
\subsection{Efficiency Analysis}
\label{subsec}
\subsubsection{Training Efficiency}
\label{subsec:training_efficiency}

Table~\ref{tab:training_cost} reports a reference training-cost comparison under the same 8$\times$V100 hardware setting.
Here, ``AR Model Training'' refers to training the full Janus Pro 1B AR model, ``Tokenizer Training'' refers to training the LlamaGen visual tokenizer used by the AR pipeline, and ``Direct U-Net Finetuning'' refers to finetuning the SD~1.5 U-Net to refine the AR-decoded output image. In contrast, \ModelName{} trains only a post-hoc discrete-to-continuous mapping branch while keeping the AR backbone, tokenizer, VAE, and denoising U-Net frozen. The reported time denotes the wall-clock training time required by each strategy, and ``Time / Ours'' reports the relative cost normalized by the training time of \ModelName{}.
Because the compared strategies optimize different objectives and modify different components, this table should be interpreted as a contextual cost comparison rather than a strictly controlled efficiency benchmark.

In this comparison, training the full Janus Pro 1B AR model requires 2926 hours, and training the LlamaGen visual tokenizer requires 875 hours. 
Directly finetuning the SD~1.5 U-Net reduces the cost but still requires 672 hours. 
In contrast, \ModelName{} requires only 96 hours, corresponding to 1.0$\times$ normalized cost, while AR model training, tokenizer training, and direct U-Net finetuning require 30.5$\times$, 9.1$\times$, and 7.0$\times$ more time, respectively. 
This highlights the practical efficiency of \ModelName{}: it improves the reconstruction path by training a post-hoc discrete-to-continuous mapping branch, while keeping the AR backbone, tokenizer, VAE, and denoising U-Net unchanged.
\begin{table*}[t]
    \centering
    \caption{\textbf{Training-time comparison of different reconstruction-improvement strategies under the same 8$\times$V100 hardware setting.}
All reported times are measured under the same hardware setting. 
Because the compared strategies optimize different objectives and modify different components, the wall-clock time should be interpreted as a contextual cost comparison, not as a strictly matched efficiency benchmark.}
    \label{tab:training_cost}
    \resizebox{\textwidth}{!}{
    \begin{tabular}{lccc}
        \toprule
        \textbf{Method} & \textbf{Hardware} & \textbf{Reported Time (Hours)} & \textbf{Time / Ours} \\
        \midrule
        AR Model Training & 8$\times$V100 & 2926 & 30.5$\times$ \\
        Tokenizer Training & 8$\times$V100 & 875 & 9.1$\times$ \\
        Direct U-Net Finetuning & 8$\times$V100 & 672 & 7.0$\times$ \\
        \rowcolor{gray!15}
        \ModelName (Ours) & \textbf{8$\times$V100} & \textbf{96} & \textbf{1.0$\times$} \\
        \bottomrule
    \end{tabular}
    }
\end{table*}

\subsubsection{Inference Efficiency under Different Sampling Steps}
\label{subsec:inference_efficiency}
We study the trade-off between reconstruction quality and inference latency by varying the number of DDIM steps ($T \in \{5, 10, 20, 50\}$).
As shown in Table~\ref{tab:inference_steps}, \ModelName{} improves over the LlamaGenVQ baseline even with a small number of denoising steps.
The baseline requires 1s per image and obtains 38.71 Accuracy and 43.90 F1.
With only $T=5$ steps, \ModelName{} increases Accuracy to 42.28 and F1 to 46.87, while requiring 2s per image.
Increasing the number of steps to $T=10$ further improves Accuracy and F1 to 43.29 and 47.25 with 5s latency.
Beyond this point, the performance largely saturates: $T=20$ and $T=50$ provide similar OCR scores, while the latency increases to 10s and 16s, respectively.
These results show that \ModelName{} introduces additional denoising cost, but this cost is controllable through the number of DDIM steps.

\begin{table*}[t]
    \centering
    \caption{
\textbf{Quality-latency trade-off under different DDIM inference steps.}
Results are evaluated on a 1K mixed validation set randomly sampled from AnyText-Benchmark and Mario-Eval. 
The LlamaGenVQ row reports the original VQ reconstruction baseline without \ModelName{}, while the \ModelName{} variants use different numbers of DDIM denoising steps. 
Latency denotes the measured per-image wall-clock time under the same evaluation setting. 
The shaded row indicates the default inference setting used in our main experiments.
}
    
    \small
    \setlength{\tabcolsep}{7pt}
    \renewcommand{\arraystretch}{1.1}
    
    \begin{tabular}{lccccc}
        \toprule
        \textbf{Configuration} 
        & \multicolumn{2}{c}{\textbf{Text Rendering}} 
        & \multicolumn{2}{c}{\textbf{Perceptual Quality}} 
        & \textbf{Latency} \\
        \cmidrule(lr){2-3} \cmidrule(lr){4-5} \cmidrule(lr){6-6}
        & Acc.$\uparrow$ & F1$\uparrow$ & SSIM$\uparrow$ & LPIPS$\downarrow$ & Time (s)$\downarrow$ \\
        \midrule
        
        LlamaGenVQ (Baseline) & 38.71 & 43.90 & 79.68 & 9.32 & 1 \\
        
        \midrule
        
        \ModelName{} ($T=5$)  & 42.28 & 46.87 & 79.87 & 9.27 & 2 \\
        \ModelName{} ($T=10$) & 43.29 & 47.25 & 79.76 & 9.21 & 5 \\
        \ModelName{} ($T=20$) & 43.37 & 47.13 & 79.79 & 9.25 & 10 \\
        \rowcolor{gray!15}
        \ModelName{} ($T=50$) & 43.39 & 47.03 & 80.01 & 9.03 & 16 \\
        
        \bottomrule
    \end{tabular}
    \label{tab:inference_steps}
\end{table*}

The results show a clear quality-latency trade-off controlled by the number of DDIM steps.
Reducing $T$ lowers inference latency and still provides consistent improvements over the LlamaGenVQ baseline, while increasing $T$ provides a quality-prioritized setting at the cost of longer inference time.
For example, \ModelName{} with $T=5$ improves Accuracy from \textbf{38.71\% to 42.28\%} with 2s latency, and $T=10$ further improves Accuracy to \textbf{43.29\%} with 5s latency.
We use $T=50$ as the default setting in the main experiments to prioritize reconstruction quality and maintain a consistent evaluation protocol across all benchmarks.
The results with fewer DDIM steps are reported to show that the inference cost of \ModelName{} is adjustable according to deployment requirements.

\subsection{Cross-Resolution Generalization}
\label{subsec:cross_resolution}

A natural question is whether \ModelName{}, trained at $512 \times 512$, can generalize to higher-resolution reconstruction.
Although \ModelName{} is implemented on a ControlNet-style SD~1.5 backbone, its high-resolution behavior differs from unconstrained text-to-image synthesis.
In text-only generation, the model must infer both global layout and local details from weak conditions in a larger latent space.
In contrast, \ModelName{} performs controlled reconstruction, where internal VQ-domain features provide multi-level spatial guidance for discrete-to-continuous latent mapping.

This leads to a key requirement for cross-resolution inference: the VQ-domain condition and the VAE latent must remain resolution-consistent.
\ModelName{} does not apply a fixed low-resolution condition to a larger latent grid.
Instead, both the VQ-domain condition and the noisy VAE latent are constructed at the target resolution, preserving spatial correspondence between the conditioning and denoising pathways.

\begin{figure}[t]
    \centering
    \includegraphics[width=\linewidth]{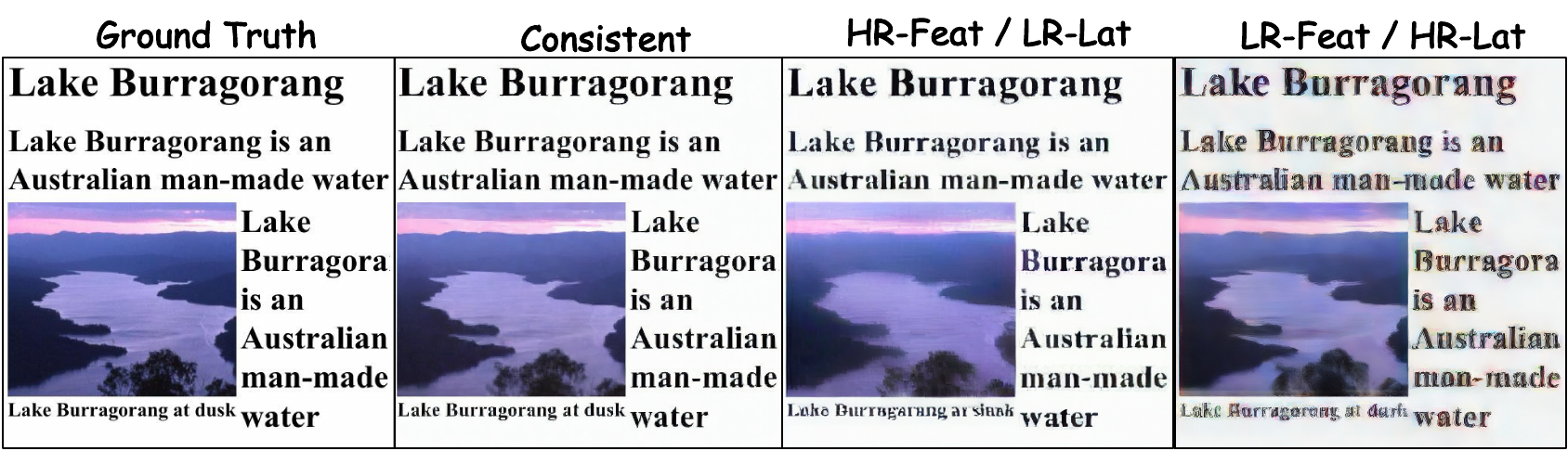}
    \caption{
\textbf{Qualitative results of the resolution consistency study.}
Consistent inference preserves global layout and local text details.
Breaking resolution consistency causes clear degradation: HR-Feat / LR-Lat weakens fine text recovery, while LR-Feat / HR-Lat produces severe artifacts and structural distortion.
}
    \label{fig:resolution_consistency}
\end{figure}

\begin{table*}[!t]
    \centering
    \caption{
\textbf{Resolution consistency study on StyledTextVisionBlend.}
Successful 1024 reconstruction requires resolution-consistent pairing between the VQ-domain condition and the VAE latent, rather than stronger high-resolution conditioning alone.
Best results are shown in \textbf{bold}.
}
    \label{tab:resolution_consistency}
    
    \resizebox{\textwidth}{!}{
    \begin{tabular}{lcccc}
        \toprule
        \textbf{Setting} & \multicolumn{4}{c}{\textbf{StyledTextVisionBlend}} \\
        \cmidrule(lr){2-5}
        & Acc.$\uparrow$ & F1$\uparrow$ & SSIM$\uparrow$ & LPIPS$\downarrow$ \\
        \midrule
        
        (Consistent) Resolution-Consistent 1024 Inference 
        & \textbf{85.89} & \textbf{87.96} & \textbf{84.23} & \textbf{9.04} \\
        
        (HR-Feat/LR-Lat) High-Resolution Features + Low-Resolution Latents 
        & 69.43 & 74.37 & 76.29 & 19.11 \\
        
        (LR-Feat/HR-Lat) Low-Resolution Features + High-Resolution Latents 
        & 57.15 & 63.82 & 72.30 & 24.86 \\
        
        \bottomrule
    \end{tabular}
    }
\end{table*}
Table~\ref{tab:resolution_consistency} shows that, in this comparison, high-resolution reconstruction cannot be achieved by stronger conditioning alone.
When the resolution correspondence between the VQ-domain condition and the VAE latent is disrupted, performance drops substantially.
Specifically, compared with resolution-consistent 1024 inference, using high-resolution VQ features with low-resolution latents reduces Accuracy from \textbf{85.89\% to 69.43\%} and increases LPIPS from \textbf{9.04 to 19.11}, while using low-resolution VQ features with high-resolution latents further reduces Accuracy to \textbf{57.15\%} and increases LPIPS to \textbf{24.86}.
This trend is also visually reflected in Fig.~\ref{fig:resolution_consistency}.
Using high-resolution VQ features with low-resolution latents weakens fine text recovery, while using low-resolution VQ features with high-resolution latents introduces severe artifacts and structural distortion.
In contrast, the resolution-consistent setting preserves both the global layout and local text details more faithfully.
These results show that \ModelName{} relies on resolution-consistent VQ-conditioned denoising: the condition and latent representation must be constructed at the same target resolution to preserve spatial correspondence during reconstruction.

\begin{figure}[t]
    \centering
    \includegraphics[width=\linewidth]{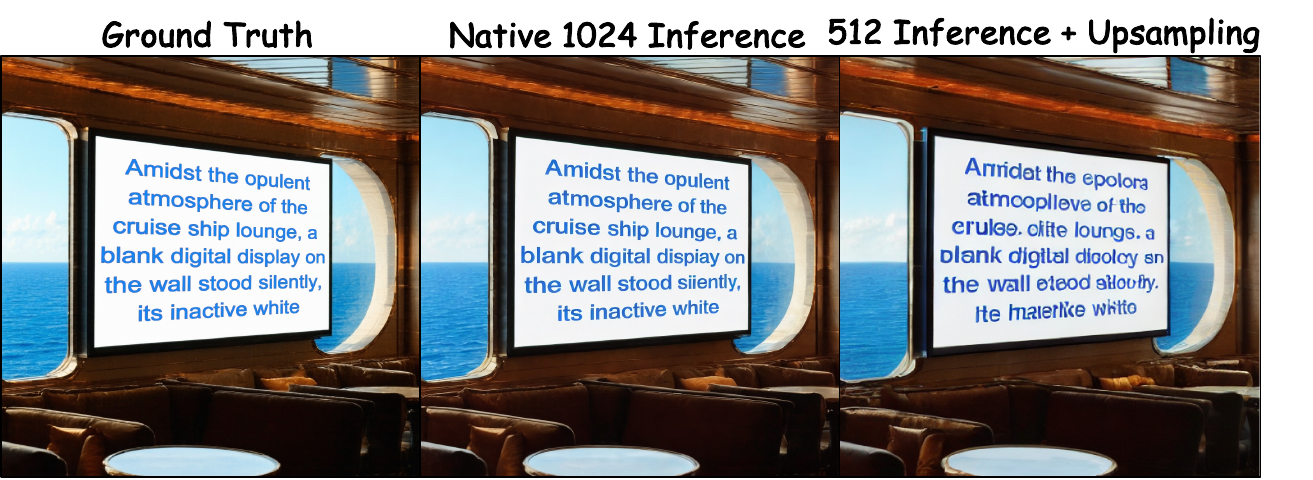}
    \caption{
\textbf{Qualitative comparison between native 1024 inference and 512 inference followed by upsampling.}
Native 1024 inference preserves clearer text structures and finer local details, showing that the improvement comes from high-resolution latent reconstruction rather than post-hoc interpolation.
}
    \label{fig:native1024_vs_upsample}
\end{figure}

\begin{table*}[t]
    \centering
    \caption{
    \textbf{Comparison between native 1024 inference and simple upsampling from 512 on StyledTextVisionBlend.}
    Native 1024 inference improves reconstruction by operating in a higher-resolution VAE latent space, rather than by post-hoc interpolation.
    Best results are shown in \textbf{bold}.
    }
    \label{tab:native1024_vs_upsample}
    
    \footnotesize
    \begin{tabularx}{\textwidth}{
    l
    >{\centering\arraybackslash}X
    >{\centering\arraybackslash}X
    >{\centering\arraybackslash}X
    >{\centering\arraybackslash}X}
        \toprule
        \textbf{Method} & \multicolumn{4}{c}{\textbf{StyledTextVisionBlend}} \\
        \cmidrule(lr){2-5}
        & Acc.$\uparrow$ & F1$\uparrow$ & SSIM$\uparrow$ & LPIPS$\downarrow$ \\
        \midrule
        
        \ModelName{} (512 inference $\rightarrow$ upsample 1024) 
        & 80.26 & 82.48 & 80.57 & 10.56 \\
        
        \rowcolor{gray!15}
        \ModelName{} (native 1024 inference) 
        & \textbf{85.89} & \textbf{87.96} & \textbf{84.23} & \textbf{9.04} \\
        
        \botrule
    \end{tabularx}
\end{table*}

Table~\ref{tab:native1024_vs_upsample} further compares native 1024 inference with 512 inference followed by image upsampling on StyledTextVisionBlend.
Native 1024 inference consistently outperforms the upsampling baseline across all metrics.
Specifically, it improves Accuracy from \textbf{80.26\% to 85.89\% (+5.63 points)} and F1 from \textbf{82.48\% to 87.96\% (+5.48 points)}, while increasing SSIM from \textbf{80.57 to 84.23} and reducing LPIPS from \textbf{10.56 to 9.04}.
These results show that the high-resolution improvement comes from performing reconstruction directly in the 1024 VAE latent space, rather than from post-hoc interpolation of a lower-resolution output.

The qualitative comparison in Fig.~\ref{fig:native1024_vs_upsample} provides the same evidence.
Native 1024 inference preserves clearer character shapes, sharper text boundaries, and finer local details, whereas 512 inference followed by upsampling produces distorted words and blurred strokes.
This comparison confirms that the observed high-resolution gains come from native latent-space reconstruction at the target resolution, rather than post-hoc image-space upsampling.

\subsection{Out-of-Distribution Generalization}
\label{subsec:ood_generalization}

\begin{table*}[t]
\caption{Out-of-distribution reconstruction results on ImageNet-1K.
\ModelName{} is trained on Mario-5M and evaluated on 5K validation images from ImageNet-1K.
FID is reported as a distribution-level reference, while PSNR, SSIM, and LPIPS measure reconstruction fidelity.
SSIM and LPIPS are multiplied by 100 for readability.}
\label{tab:recon_metrics}

\footnotesize
\begin{tabularx}{\textwidth}{
>{\raggedright\arraybackslash}X
>{\centering\arraybackslash}X
>{\centering\arraybackslash}X
>{\centering\arraybackslash}X
>{\centering\arraybackslash}X}
\toprule
\textbf{Configuration} & \textbf{FID$\downarrow$} & \textbf{PSNR$\uparrow$} & \textbf{SSIM$\uparrow$} & \textbf{LPIPS$\downarrow$} \\
\midrule
Base VQ Decoder & 16.39 & 23.05 & 59.39 & 17.23 \\
\rowcolor{gray!15}
\ModelName{} (Ours) & 19.06 & 24.15 & 61.95 & 15.65 \\
\botrule
\end{tabularx}
\end{table*}
We further evaluate \ModelName{} on 5K ImageNet-1K validation images after training only on Mario-5M.
Since ImageNet-1K is not text-rich and differs from the training distribution, this experiment does not directly evaluate the text reconstruction setting studied in the main results.
Instead, it provides an additional test of reconstruction behavior under a distribution shift.

As shown in Table~\ref{tab:recon_metrics}, \ModelName{} improves sample-wise reconstruction metrics over the base VQ decoder.
PSNR increases from \textbf{23.05 to 24.15}, SSIM increases from \textbf{59.39 to 61.95}, and LPIPS decreases from \textbf{17.23 to 15.65}.
These results indicate that \ModelName{} improves reconstruction fidelity and perceptual similarity on ImageNet-1K despite being trained on Mario-5M.

However, FID increases from \textbf{16.39 to 19.06}, showing that the improvement in sample-wise reconstruction metrics does not translate into better distribution-level matching on ImageNet-1K.
Therefore, this experiment shows that \ModelName{} can improve sample-wise reconstruction quality under this distribution shift, but it does not show improved distribution-level matching on ImageNet-1K.

\section{Conclusion and Limitations}
\label{sec}

This work studies the reconstruction bottleneck introduced by VQ-based tokenization in autoregressive (AR) text-rich image generation.
Specifically, we propose Discrete-to-Continuous Latent Mapping (\ModelName{}), a plug-and-play framework that maps internal VQ-domain features into the continuous VAE latent space through VQ-conditioned denoising at inference time.
Experiments on AR generation and direct reconstruction show that \ModelName{} improves OCR-oriented text fidelity in most tested settings across different backbones, tokenizers, and resolutions, while generally preserving reconstruction quality.
These gains are achieved without changing the original tokenizer, token space, or AR backbone in existing pipelines, and require training only a post-hoc mapping branch.
Together, these results demonstrate that discrete-to-continuous latent mapping provides a practical and lower-cost alternative to AR retraining or tokenizer replacement for alleviating reconstruction bottlenecks in discrete-token-based generation systems.

\ModelName{} also has several limitations.
First, although \ModelName{} trains only a post-hoc mapping branch and does not update the AR backbone or VQ tokenizer, it introduces this branch together with a frozen VAE and a frozen denoising U-Net, increasing the total parameter count of the generation pipeline.
Second, \ModelName{} introduces additional inference latency because it performs iterative latent-space denoising instead of a single VQ decoder forward pass. 
Using fewer DDIM steps can reduce this cost, but the inference time remains higher than that of the original VQ reconstruction path.
Third, \ModelName{} improves the reconstruction path after token prediction.
When the upstream AR model predicts incorrect visual tokens, misplaced text regions, or inconsistent character layouts, the mapping process cannot reliably recover the intended content.

\section*{Declarations}

\begin{itemize}
    \item \textbf{Funding:} Not applicable.
    
    \item \textbf{Conflict of interest:} The authors declare no competing interests.
    
    \item \textbf{Ethics approval:} Not applicable.
    
    \item \textbf{Consent to participate:} Not applicable.
    
    \item \textbf{Consent for publication:} Not applicable.
    
    \item \textbf{Availability of data and materials:} Code and models will be released.
    
    \item \textbf{Code availability:} Code and models will be released.
    
    \item \textbf{Authors' contributions:} All authors contributed to the design, experiments, and writing of this paper.
\end{itemize}

\bibliography{main}
\end{document}